\documentclass[letterpaper]{article}
\usepackage[preprint]{aaai2027}
\usepackage[hyphens]{url}
\usepackage{graphicx}
\usepackage{natbib}
\usepackage{caption}
\usepackage{amsmath}
\usepackage{amssymb}
\usepackage{booktabs}
\usepackage{makecell}
\usepackage{float}
\renewenvironment{links}{\newcommand{\link}[2]{\par\textbf{##1}: \url{##2}}\setlength{\hangindent}{10pt}\setlength{\parskip}{2pt}\begin{flushleft}}{\end{flushleft}\vskip 1ex}

\title{A Small-Model Approach to Zero-Shot Perturbation Response Prediction}

\author{
    Yusif Mukhtarov\textsuperscript{\rm 1},
    Aleksandr Sharipov\textsuperscript{\rm 2},
    Igor Molybog\textsuperscript{\rm 3}
}
\affiliations{
    \textsuperscript{\rm 1}Bah\c{c}e\c{s}ehir Cyprus University\\
    \textsuperscript{\rm 2}Independent Researcher\\
    \textsuperscript{\rm 3}University of Hawai`i at M\=anoa\\
    yusif.mukhtarovv@gmail.com, tehadawest@gmail.com, molybog@hawaii.edu
}

\begin{document}

\maketitle

\begin{abstract}
Predicting a genetic perturbation's response is a central open problem in cell modeling. Much recent progress has come from training large generative models on extensive single-cell datasets. We examine whether such scale is necessary. We study compositional zero-shot prediction: each test perturbation is measured only in other cell lines, and the target cell line only under other perturbations, so every test pair of perturbation and cell line is unseen. Our compact model obtains the best average rank across seven evaluation metrics when placed alongside the published results of twenty-six other entries: an average rank of $8.43$, ahead of the two published generative models in the comparison, at average ranks of $9.29$ and $10.00$. Many generative approaches predict the full post-perturbation gene expression vector. We predict the response and add it to gene expression vectors from control cells. This construction preserves measured control-population variation and limits the learned quantity to the perturbation response. The model combines measured perturbation responses from existing datasets through kernel ridge regression, per-gene ridge regression, and a small neural network. It also ranks above six controlled baselines on the H1 cell line and on a second cell line, K562. It provides an interpretable and inexpensive comparison with increasingly large perturbation-response models. Its behavior also identifies limitations of the available data: each of three further datasets from other cell lines that we averaged into the model worsened its average rank.
\end{abstract}

\begin{links}
    \link{Code}{https://github.com/yusif-mukhtarov/small-model-perturbation}
\end{links}

\section{Introduction}
\label{sec:introduction}

Biological perturbations can be genetic, chemical, or physical. Measuring how
they alter gene expression can help a laboratory prioritize interventions
before running costly experiments. Gene expression is only one part of this
goal. Relating gene expression to properties of a cell population, such as a
disease phenotype, is a separate problem that we do not address. We study
genetic perturbations because single-cell CRISPR interference data provide a
measured benchmark for one part of the broader perturbation-modeling problem
\citep{roohani2025turingtest}.

We define the following terms once and use them throughout. A \emph{cell} is a
biological object represented in our data by a gene expression vector,
belonging to a cell line and having a condition attribute: either control or
a specific perturbation. A \emph{gene} is one of the $G=18{,}080$ coordinates
of that vector. Raw sequencing measurements are counts; the model uses normalized,
log-transformed expression values. A \emph{cell line} is one human cell population, such as H1 or
K562, profiled in one or more datasets. A \emph{perturbation} is a single
CRISPR interference intervention that suppresses its \emph{target
gene}. Wherever this paper reports a number of interventions, that number counts
perturbations. A \emph{control cell} received a non-targeting CRISPR construct
in the same experiment as the perturbed cells. The \emph{response} of a
perturbation in a cell line is the difference between the mean gene expression
vector of cells receiving that perturbation and the mean gene expression vector
of control cells in that cell line.

A model predicting the response to an unmeasured perturbation would let a
laboratory rank which target genes to suppress experimentally. We aim to
predict transcriptome-wide responses after suppressing a target gene. During
training, no response measurement for that perturbation is available in the
cell line of interest. Its response may have been measured in other cell
lines, and other perturbations have been measured in the cell line of
interest. Each part of the pair is therefore known, but the pair itself is
unseen. We call this \emph{compositional zero-shot perturbation response
prediction}. Perturbations measured in no cell line are outside our scope.
Recent work approaches this task with large generative models trained on up
to millions of cells (Section~\ref{sec:related}). We ask whether that scale is necessary and
what a deliberately small model reveals about the remaining difficulty.

Two choices define our approach. First, we predict the response instead of a
complete gene expression vector. The evaluation protocol provides measured
H1 control cells, so the predicted response can be added to their gene
expression vectors. Second, we represent a perturbation by its measured
responses in other cell lines, rather than only by an embedding of its target
gene. Similarities between these measured responses identify relevant H1
training perturbations. Kernel ridge regression, per-gene ridge regression,
and a small neural network then contribute to the predicted response.

The paper makes three contributions.

\textbf{A compact model that is competitive with large ones.}
With no single-cell pretraining, it places first on average rank
across the seven evaluation metrics when scored alongside the published
results of twenty-six other entries on a public benchmark, ahead of two far
larger generative systems (Section~\ref{sec:main-comparison}). It also ranks
above six controlled baselines in H1 and in a second cell line, K562
(Section~\ref{sec:controlled-baselines}).

\textbf{Evidence that averaging in more data from other cell lines does not
help.} Because the model consumes measured perturbation responses directly,
the value of a candidate dataset can be measured directly, by adding it and
retraining. Each of three further datasets from foreign cell lines that we averaged
into the model worsened its average rank, while perturbations measured in H1
helped (Section~\ref{sec:data-value}). Coverage of the evaluated perturbations
does not explain this: the most damaging dataset covered most of them.

\textbf{A decomposition of where the remaining error lies.} Because the model
predicts the direction of a response separately from its magnitude, it can be
asked which of the two it gets wrong. Supplying the true direction of every
response is worth about four times as much as supplying its true magnitude,
so direction, not magnitude, is the binding constraint
(Section~\ref{sec:where-error}). We also report diagnostics that aggregate
scores hide: some perturbations are predicted in the wrong direction
entirely, and the range of response magnitudes is compressed in a way no
global rescaling can repair.

Together these results locate the difficulty in a place more pretraining
data does not obviously reach, and show the standard metrics disagree enough
that no single number settles the question.
\section{Related Work}
\label{sec:related}

\paragraph{Measuring perturbation responses.} Pooled CRISPR screens with
single-cell readout \citep{dixit2016perturbseq} measure the transcriptional
consequence of suppressing a gene at scale, later extended to genetic
interactions \citep{norman2019gi} and to genome-scale coverage in single cell
lines \citep{replogle2022mapping}. The resulting datasets are numerous but
heterogeneous in protocol and cell line \citep{peidli2024scperturb}, which
makes the choice of what to transfer a live question.

\paragraph{Perturbation-response prediction.} Model-based approaches range from latent-variable
models of dose and combination effects \citep{lotfollahi2023cpa}, through
graph-based methods using known gene relationships \citep{roohani2024gears},
to transformers pretrained on large single-cell corpora \citep{cui2024scgpt}.
\citet{ahlmanneltze2025linear} evaluated five such foundation models and two
further deep architectures against deliberately basic linear baselines and
found no advantage on perturbations held out from training. Their baseline predicts
the response $\delta_i = x_i - x_{i,\text{base}}$ and adds it to the control gene
expression vector; we predict the same quantity. Their held-out-perturbation experiments keep
the cell line fixed, so the model always has measurements from the same
context to lean on. When that context is removed it is not obvious a simple
predictor still has enough to work with, and that is the case we examine.

\paragraph{Generative comparator systems.} \citet{yan2026primeflow} fit a
flow-matching model over expression space, trained on a data atlas of 7.0
million cells. \citet{zhang2026lingshu} take a generative view: a masked
diffusion process learns the distribution of gene expression vectors over the
full gene panel, conditioned on perturbation identity and cell line, trained on about
0.6 million cells, with classifier-free guidance and, at inference, a prior that holds fixed
the genes the same perturbation downregulates in other cell lines. Both are far larger than our model.

\paragraph{Information available to the comparators.} Both systems use responses of the
evaluated perturbations measured in cell lines other than H1, and both treat
that as legitimate training signal. This applies to our work as much as to
theirs: what is withheld is the response \emph{in H1}, not knowledge of the
perturbation in general, as in the compositional zero-shot setting defined in
Section~\ref{sec:introduction}.
\section{Task and Evaluation}
\label{sec:task}

We adopt the split and scoring protocol released with the Virtual Cell
Challenge as our benchmark of measured, held-out perturbation responses
\citep{roohani2025turingtest,arcinstitute2025behind}. We chose it because it
is the reference academic benchmark for this task: it is the only public
setting where twenty-six entries have published results on the same held-out
perturbations. It scores predictions
against single-cell RNA-sequencing gene expression vectors from the H1 cell line for 300
perturbations, split into 150 training, 50 validation, and 100 test
perturbations. We verified by direct inspection that the three sets are
disjoint and that the released files share one set of control cells.
Appendix J gives the full construction detail.
Everything beyond the split and the metrics is our own: which measurements
to use as evidence for a held-out perturbation, how to combine them, and
which questions to ask of the result.

\paragraph{Metrics.} Single-cell sequencing is destructive, so paired
before-and-after measurements of the same cell do not exist. Evaluation
compares predicted and measured gene expression vector distributions for a
perturbation, using \texttt{cell-eval} \citep{celleval2026}. Seven metrics
are computed from the difference between predicted and true gene expression
vector distributions: the differential expression score (DES), the
perturbation discrimination score (PDS), mean absolute error (MAE), Pearson
response correlation, Spearman correlation of log fold-change, Spearman
correlation of differential-expression count, and the area under the
precision-recall curve (AUPRC). Appendix A defines each
metric.

The seven measure different aspects of prediction quality, so we report all
of them and summarize performance by average rank, the
criterion of the benchmark's Generalist Prize
\citep{arcinstitute2025wrapup}. A composite of DES, PDS, and MAE, each
normalized against a fixed baseline and averaged, is also published; we
report it alongside but do not treat it as primary. Its baseline clipping
can remove MAE's contribution, so it can rise while MAE worsens (Appendix A).
\section{Data}
\label{sec:data}

The benchmark provides 50 validation and 100 test perturbations in H1. The
Perturbed and Control columns in Table~\ref{tab:datasets} report the numbers of cells in those two groups, summed over all
perturbations in a dataset.

The first block of Table~\ref{tab:datasets} is the 150-perturbation H1
training file released with the benchmark \citep{roohani2025turingtest}, the
only fitted supervision for the original H1 experiment. Eight further Perturb-seq datasets are
used, none released with the benchmark and none new to this work: five probe
pathway-specific stimulation (interferon-$\gamma$, interferon-$\beta$, tumor
necrosis factor-$\alpha$, insulin, transforming growth factor-$\beta$)
\citep{jiang2025pathway}, each pooling six cell lines, and three are screens from
\citet{replogle2022mapping}: one genome-wide screen in K562 and two essential-gene screens in K562 and RPE1. The KOLF2.1J Perturbation Cell
Atlas \citep{kolfatlas2026}, a genome-scale screen in an induced pluripotent
stem cell line, is also external but supplies a separate
response vector as precomputed z-scores rather than raw counts.

\begin{table*}[!t]
\centering
\small
\begin{tabular}{lrrrrr}
\toprule
Dataset & Perturbed & Control & Perturbations & In test & In val \\
\midrule
H1 training & 183{,}097 & 38{,}176 & 150 & 0 & 0 \\
\midrule
IFN-$\gamma$ & 232{,}460 & 12{,}780 & 59 & 2 & 0 \\
IFN-$\beta$ & 313{,}960 & 14{,}582 & 61 & 1 & 0 \\
TNF-$\alpha$ & 365{,}534 & 21{,}097 & 55 & 1 & 0 \\
Insulin & 405{,}456 & 26{,}001 & 44 & 1 & 1 \\
TGF-$\beta$ & 226{,}797 & 9{,}809 & 52 & 2 & 0 \\
Replogle K562 genome-wide & 1{,}914{,}250 & 75{,}328 & 9{,}866 & 97 & 47 \\
Replogle K562 essential & 299{,}694 & 10{,}691 & 2{,}057 & 28 & 18 \\
Replogle RPE1 essential & 236{,}429 & 11{,}485 & 2{,}393 & 31 & 18 \\
KOLF2.1J atlas & n/a & n/a & 10{,}167 & 91 & 45 \\
\midrule
\midrule
Supplementary lines (5) & 68{,}692 & 114{,}493 & 183 & 0 & 47 \\
VIPerturb K562 & 7{,}189 & 7{,}949 & 145 & 53 & 23 \\
CD4$^+$ T cell & 47{,}483 & 94{,}017 & 269 & 91 & 44 \\
Feng iPSC & n/a & n/a & 6{,}673 & 83 & 44 \\
\bottomrule
\end{tabular}
\caption{Datasets the model uses (first two blocks) and datasets evaluated and not used (last block). For rows containing several cell lines, cell counts are summed and the perturbation count is their union. The KOLF2.1J atlas and Feng iPSC screen enter as precomputed response vectors, so no cell counts are given (n/a). For the supplementary lines, VIPerturb K562 and CD4$^+$ T cells, the counts cover only the benchmark's 300 perturbations.}
\label{tab:datasets}
\end{table*}

The last two columns report how many validation and test perturbations occur
in each candidate dataset. A perturbation absent from a dataset receives no measured response from it.
The last two columns therefore bound the number of validation and test
perturbations to which each dataset can contribute measured responses. One
screen, Replogle K562 genome-wide, covers 97 of the 100 test perturbations.
The other seven external datasets add no test perturbations beyond those 97.
The KOLF2.1J atlas covers 91, including the three the external datasets miss,
so every test perturbation has a measured response in at least one used
dataset; the model is never asked to predict a perturbation for which it holds
no measurement.

The final block reports four datasets evaluated and not used. The five
supplementary cell lines are released with the benchmark and profiled under
the same construct library; VIPerturb K562 \citep{bradu2026viperturb} is an independent
genome-wide screen in K562; the CD4$^+$ T cell dataset \citep{zhu2025cd4} is the only
primary-cell dataset considered; the Feng iPSC screen \citep{feng2025ipsc} is a second
induced pluripotent stem cell screen, overlapping the cellular context of the
KOLF2.1J atlas but a distinct dataset.

For the second target cell line, K562, we use Replogle K562 genome-wide data
for the 268 benchmark perturbations with at least 50 cells. External profiles
then come from H1, RPE1 and the pathway datasets without their K562 cells, so
no measured K562 response enters a source profile.
\section{Method}
\label{sec:method}

\subsection{Overview}

\begin{figure*}[t]
\centering
\includegraphics[width=\textwidth]{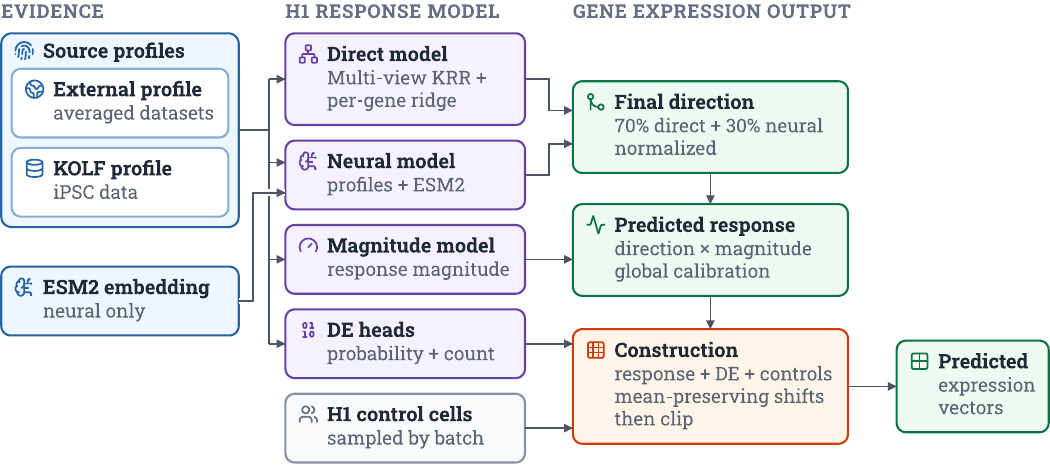}
\caption{Inference workflow. Source profiles feed the direct, neural and
magnitude models and the DE heads; the ESM2 embedding feeds only the neural
model. Construction adds the predicted response to sampled H1 control-cell
gene expression vectors to produce predicted expression vectors.}
\label{fig:workflow}
\end{figure*}

Our model predicts the H1 response of a perturbation, as defined in
Section~\ref{sec:introduction}, and turns it into predicted gene expression
vectors. It works in three stages, shown in Figure~\ref{fig:workflow}. First,
two \emph{source profiles} summarize how the perturbation changed gene
expression in other cell lines. Second, a \emph{direct model} and a
\emph{neural model} predict the \emph{direction} of the H1 response: which
genes change, with which sign, and how strongly relative to each other. A
\emph{magnitude model} predicts the overall size of the response. Third,
\emph{construction} adds the predicted response to gene expression vectors of
measured H1 control cells. Two differential-expression (DE) heads predict
which genes respond and how many.

All fitted components are trained only on the 150 H1 training perturbations.
For a held-out perturbation, the model reads its source profiles and, in the
neural model only, an ESM2 embedding of its target gene's protein
\citep{lin2023esm2}. Appendix~\ref{sec:appendix-profiles} defines every
step formally, and Appendix~\ref{sec:appendix-constants} lists every
constant.

\subsection{Source profiles}
\label{sec:method-response}

The response of perturbation $p$ in a dataset $d$ is the difference between
two mean gene expression vectors,
\begin{equation}
\boldsymbol{\Delta}^{d}_{p}
=\overline{\mathbf{x}}^{d}_{p}-\overline{\mathbf{x}}^{d}_{\mathrm{control}}
\in\mathbb{R}^{G},
\label{eq:h1-response}
\end{equation}
where $\overline{\mathbf{x}}^{d}_{p}$ averages the gene expression vectors of
the cells in $d$ that receive $p$, and
$\overline{\mathbf{x}}^{d}_{\mathrm{control}}$ averages those of its control
cells. Expression is normalized to the dataset's median library size and
log-transformed. Genes that $d$ does not measure are set to zero. The
prediction target is the H1 response $\boldsymbol{\Delta}^{\mathrm{H1}}_{p}$.

Each perturbation has two source profiles, both vectors in $\mathbb{R}^{G}$.
The \emph{external profile} $\mathbf{f}^{E}_{p}$ averages
\eqref{eq:h1-response} over the external datasets of
Table~\ref{tab:datasets} that contain $p$. The \emph{KOLF profile}
$\mathbf{f}^{K}_{p}$ comes from the KOLF2.1J screen in induced pluripotent
stem cells, which are pluripotent like H1 \citep{kolfatlas2026}. It is
released as z-scores: each gene's change divided by that gene's standard
deviation across control cells. Because the two profiles are on different
scales, we keep them separate. A missing profile is a zero vector.

\subsection{Response direction}

\paragraph{Direct model.} Perturbations whose source profiles are similar
should also have similar H1 responses. Kernel ridge regression (KRR) uses
this idea: it predicts the H1 response of a new perturbation from the H1
responses of training perturbations with similar source profiles. Similarity
is the cosine similarity of the source profiles, computed for each profile
and combined with the KOLF profile weighted four times the external one; we
call this kernel \emph{multi-view}. Before comparing two profiles, we set the
coordinate of the perturbation's own target gene to zero, because the
suppressed target gene would otherwise dominate the similarity. A per-gene
ridge regression complements KRR: for each gene, it fits a linear map from
that gene's two source-profile values to its H1 response. The direct model
averages the KRR and per-gene ridge predictions with weights $0.7$ and $0.3$.

\paragraph{Neural model.} Three small networks, each with $183{,}072$
parameters, predict the response from summary features of the two source
profiles and the ESM2 embedding. The neural model averages their
predictions.

\paragraph{Final direction.} We rescale the direct and neural predictions to
mean absolute value one and average them with weights $0.7$ and $0.3$. After
rescaling once more, the result $\mathbf{d}_{p}$ is the final direction: the
sign and relative size of the change in every gene.

\subsection{Magnitude and calibration}

The magnitude model predicts $a_{p}$, the mean absolute value of the H1
response, which measures how strongly $p$ changes expression overall. It is
a second KRR on the source profiles, limited to the 5th--95th percentile of
the training magnitudes. The predicted response is
\begin{equation}
\boldsymbol{\Delta}^{*}_{p}=\kappa\,a_{p}\,\mathbf{d}_{p}.
\label{eq:predicted-response}
\end{equation}
The factor $\kappa$ is shared by all held-out perturbations. It sets their
average mean absolute response to $0.13$ and keeps their relative
magnitudes. No measured held-out response enters $\kappa$, but $\kappa$
depends on which perturbations are predicted together, so this calibration
is transductive.

\subsection{Differential-expression heads}

A perturbation changes some genes and leaves most unchanged, and a changed
gene often shifts in only part of the cells. Two DE heads reproduce this. The
\emph{probability head} predicts, for every gene, the probability that it is
differentially expressed. It averages the DE labels of the 120 H1 training
perturbations with the most similar source profiles, giving more weight to
closer ones. The labels come from cell-level tests that compare perturbed
cells with control cells, using \texttt{pdex} \citep{pdex2026} at false
discovery rate $0.05$. The \emph{count head} predicts how many genes are
differentially expressed. It is an extremely randomized trees regressor
\citep{geurts2006extremely} on summaries of the probabilities and the source
profiles.

\subsection{Construction of predicted expression vectors}

The evaluation asks for $n_{p}$ predicted expression vectors per
perturbation. Each starts as the gene expression vector of an H1 control
cell, sampled from the required batch. For every gene, we then choose which
of the $n_{p}$ vectors receive its change: genes ranked high by the DE heads
are given to many vectors, all other genes to few
(Appendix~\ref{sec:appendix-construction}). If $m_{pg}$ vectors receive
gene $g$, each of them receives $n_{p}\Delta^{*}_{pg}/m_{pg}$, so the average
change over the $n_{p}$ vectors equals the predicted response
$\Delta^{*}_{pg}$ exactly. Finally, values are clipped to $[0,U]$. Control
expression is normalized with the median library size of the evaluation
file, and $U$ is the largest normalized value in that file plus $1.3$. We
also evaluate a variant that computes both statistics from control cells
only.
\section{Experiments}
\label{sec:experiments}

Unless labeled validation, original results come from the complete held-out
H1 test split (170{,}846 cells, 100 perturbations). Additional experiments use
a fresh rebuild from public data, two further H1 splits, and K562 as a second
target cell line. No measured held-out response informs any coefficient.
Out-of-fold evaluation on the 150 training perturbations supports every
regularization strength and component weight (Appendix~\ref{app:evidence-boundary}).
The target mean absolute response and the direct/neural mixture were fixed
before held-out scoring. Both were swept afterward to analyze metric
behavior, not for model selection.

\paragraph{Variation across runs.} Rescoring the identical fitted model under
four responder-sampling seeds gives a composite of
$0.2085 \pm 0.00065$ on test and $0.2138 \pm 0.00112$ on validation ($n=4$);
tables report seed $0$. This spread covers rescoring, not retraining. Two additional
three-network ensembles, using seeds 45--47 and 48--50, give rebuilt
average ranks $8.43$ and $8.57$, respectively (Appendix~\ref{app:additional-stability}).

\subsection{Comparison with published results}
\label{sec:main-comparison}

Table~\ref{tab:main} places our model against the five strongest of the
twenty-six entries whose per-metric results are published by
\citet{zhang2026lingshu}. Because the metrics disagree, the benchmark's Generalist Prize ranks
by average rank; we recompute that statistic over all twenty-six entries plus
our model, so every system is ranked on one pool of twenty-seven.

\begin{table*}[!t]
\centering
\footnotesize
\setlength{\tabcolsep}{4.2pt}
\begin{tabular}{lcccccccc}
\toprule
System & Avg.\ rank $\downarrow$ & DES $\uparrow$ & PDS $\uparrow$ & MAE $\downarrow$ & Sp.\ \#DEG $\uparrow$ & Sp.\ LFC $\uparrow$ & AUPRC $\uparrow$ & Pearson $\Delta$ $\uparrow$ \\
\midrule
\textbf{Ours} & \textbf{8.43} & 0.230 & 0.752 & 0.081 & \textbf{0.611} & \textbf{0.445} & 0.246 & 0.256 \\
Lingshu-Cell \citep{zhang2026lingshu} & 9.29 & 0.216 & 0.748 & \textbf{0.052} & 0.394 & 0.331 & 0.272 & \textbf{0.306} \\
PRiMeFlow \citep{yan2026primeflow} & 10.00 & 0.228 & 0.747 & 0.086 & 0.473 & 0.396 & 0.266 & 0.203 \\
xBio & 11.29 & 0.305 & \textbf{0.811} & 0.770 & 0.564 & 0.087 & 0.252 & 0.217 \\
Cellock Holmes & 11.57 & \textbf{0.356} & 0.679 & 0.239 & 0.000 & 0.238 & \textbf{0.576} & 0.125 \\
Shippers & 11.71 & 0.354 & 0.699 & 0.231 & 0.000 & 0.227 & \textbf{0.576} & 0.123 \\
\bottomrule
\end{tabular}
\caption{Original H1 test results and the five strongest published entries.
PRiMeFlow is its authors' best configuration, listed as \emph{cleopatra}.
Average rank uses all 26 published entries plus our model, with minimum
rank for ties. We ran \texttt{cell-eval} 0.7.2 on the public split and test
file; before adding our entry, our ranking reproduces all 26 published
average ranks within $0.05$ (maximum difference $0.043$). This is a post-hoc
comparison against published values. Bold marks the best value shown.}
\label{tab:main}
\end{table*}

Our model has the best average rank of the twenty-seven, ahead of
Lingshu-Cell and of PRiMeFlow, from the team that won the benchmark's
Generalist Prize \citep{arcinstitute2025wrapup}. The margin is under one rank position, so we claim
non-separation, not superiority. The benchmark does not distinguish our
compact model from far larger systems. Removing any one metric,
our model still ranks ahead of PRiMeFlow in all seven cases and of
Lingshu-Cell in six (Appendix~\ref{app:construction-sensitivity}).

The pattern of per-metric ranks is more informative than the ordering. Our
strength is ordering: in the top three on log fold-change Spearman, Pearson,
mean absolute error and differential-expression-count Spearman. Its
weakness is set overlap: twenty-fourth on DES and eighteenth on AUPRC. Among
the twenty-three entries above it on DES, twenty-one rank below it on
differential-expression-count Spearman and six score zero there.
No entry is top-ten on all seven metrics, and each ranks twentieth or worse
on at least one. Since no system does well on every metric, we optimize the
balance across all seven, which average rank measures. Our median per-metric
rank is third; the next best is eighth. DES and AUPRC depend on cell-level
DE calls, whereas Pearson and log-fold-change correlation summarize mean
responses, so the DE heads and construction affect them differently. Four
sampling seeds give DES standard deviation $0.0016$ (Appendix K); increasing
the scale cannot improve DE overlap without a Pearson cost (Appendix M).

\subsection{Controlled baselines and additional targets}
\label{sec:controlled-baselines}

\begin{table}[!htb]
\centering
\footnotesize
\setlength{\tabcolsep}{4pt}
\begin{tabular}{lrrrr}
\toprule
Method & \makecell{H1\\rank$_{27}$} & \makecell{H1\\$r$} & \makecell{K562\\rank$_7$} & \makecell{K562\\$r$} \\
\midrule
Full model & 8.43 & 0.257 & 1.86 & 0.128 \\
\makecell[l]{Similarity-weighted\\transfer} & 12.00 & 0.201 & 3.10 & 0.117 \\
Training mean & 12.57 & 0.154 & 4.81 & 0.081 \\
Linear model & 12.57 & 0.156 & 4.38 & 0.082 \\
Per-gene ridge & 13.29 & 0.140 & 3.57 & 0.085 \\
External profile directly & 17.29 & 0.093 & 3.52 & 0.086 \\
KOLF profile directly & 17.29 & 0.096 & 6.76 & 0.028 \\
\bottomrule
\end{tabular}
\caption{Controlled baselines. H1 uses the rebuilt official split, ranked against 26 published entries. K562 rank averages three folds within these seven methods; its Pearson $r$ pools 268 perturbations. Lower rank and higher $r$ are better. DE heads and construction are shared within each split.}
\label{tab:controlled-summary}
\end{table}

Six baselines replace only the direct, neural and magnitude models, keeping
the same calibration, DE heads, construction and evaluator
(Table~\ref{tab:controlled-summary}).
The rebuilt full model ranks $8.43$, with Pearson $0.2570$ versus the
original $0.2556$. Similarity-weighted transfer, modeled on the published
description of TransPert, the third-place entry \citep{arcinstitute2025wrapup}, ranks $12.00$
with Pearson $0.201$; other baselines rank $12.57$ or worse. This baseline tests
that aggregation strategy rather than reproducing TransPert. Per-gene ridge
alone improves DES ($0.248$ versus $0.230$), while reducing Pearson to
$0.140$ and giving average rank $13.29$.

Two further $150/50/100$ H1 training/calibration/test splits give Pearson
$0.265$ and $0.285$. The three splits test all 300 perturbations once.
The full model has the best
fold-averaged rank among the seven methods ($2.29$; next $3.14$). Paired
Wilcoxon tests favor it over each baseline on Pearson, log-fold-change
correlation and PDS ($p<0.001$).

On K562, three folds test each of 268 perturbations once, excluding K562
measurements from all source profiles and keeping H1 constants unchanged.
The full model again has the best seven-method average rank ($1.86$; next
$3.10$), and higher Pearson and log-fold-change correlation than each
baseline in paired tests ($p<0.001$).
Appendices~\ref{app:additional-protocol}--\ref{app:additional-targets}
give protocols, all metrics and uncertainty estimates.

\begin{table*}[!t]
\centering
\footnotesize
\setlength{\tabcolsep}{4pt}
\begin{tabular}{lccccccccc}
\toprule
Configuration & \makecell{Rank\\of 27 $\downarrow$} & DES $\uparrow$ & PDS $\uparrow$ & MAE $\downarrow$ & Sp.\ \#DEG $\uparrow$ & Sp.\ LFC $\uparrow$ & AUPRC $\uparrow$ & Pearson $\Delta$ $\uparrow$ & Comp.\ $\uparrow$ \\
\midrule
Deployed model & \textbf{8.43} & 0.2295 & 0.7522 & 0.0814 & 0.6110 & 0.4446 & 0.2465 & \textbf{0.2556} & 0.2094 \\
\addlinespace[2pt]
\multicolumn{10}{l}{\emph{Removing one fitted component}} \\
\quad direct: without kernel ridge   & 10.29 & 0.2330 & 0.7275 & 0.0823 & \textbf{0.6165} & 0.3601 & 0.2457 & 0.1900 & 0.1938 \\
\quad direct: without per-gene ridge & 9.00 & 0.2255 & 0.7404 & 0.0813 & 0.6113 & \textbf{0.4461} & 0.2455 & 0.2323 & 0.1998 \\
\quad without neural model & 8.71 & 0.2244 & 0.7493 & 0.0821 & 0.6110 & 0.4221 & 0.2445 & 0.2428 & 0.2055 \\
\quad without magnitude model  & 8.71 & 0.2260 & 0.7476 & 0.0732 & 0.6115 & 0.4438 & 0.2459 & 0.2541 & 0.2050 \\
\addlinespace[2pt]
\multicolumn{10}{l}{\emph{Adding measurements to the external source profile}} \\
\quad $+$ supplementary lines (440) & 11.14 & 0.2210 & 0.7064 & 0.0766 & 0.6122 & 0.3789 & 0.2403 & 0.1761 & 0.1749 \\
\quad $+$ VIPerturb K562 (145)   & 9.57 & 0.2144 & 0.7370 & 0.0783 & 0.5340 & 0.4365 & 0.2461 & 0.2546 & 0.1934 \\
\quad $+$ CD4$^+$ T cell (269)   & 12.29 & 0.2116 & 0.6993 & 0.0791 & 0.3455 & 0.4202 & 0.2441 & 0.2459 & 0.1665 \\
\quad $+$ both (414)             & 12.14 & 0.2099 & 0.7022 & 0.0772 & 0.3228 & 0.4235 & 0.2437 & 0.2468 & 0.1678 \\
\addlinespace[2pt]
\multicolumn{10}{l}{\emph{Restricting H1 training perturbations}} \\
\quad 25 of 150  & 13.43 & \textbf{0.2340} & 0.6202 & 0.0843 & 0.4249 & 0.3419 & \textbf{0.2499} & 0.1766 & 0.1206 \\
\quad 50 of 150  & 14.29 & 0.1967 & 0.5803 & \textbf{0.0663} & 0.2001 & 0.3522 & 0.2462 & 0.1784 & 0.0793 \\
\quad 100 of 150 & 9.14 & 0.2283 & \textbf{0.7613} & 0.0903 & 0.5228 & 0.4308 & 0.2411 & 0.2378 & \textbf{0.2152} \\
\bottomrule
\end{tabular}
\caption{Original H1 test ablations, each retrained and scored end to end.
Each block changes one component, data input or training size relative to
the deployed model. Parentheses count added perturbation-by-cell-line
measurements in the external profile, not additional H1 supervision; the
supplementary lines supply 440 measurements over 183 perturbations.
Each configuration is inserted separately into the 26 published entries,
so average rank is comparable to Table~\ref{tab:main}. The composite is
secondary; its rescoring standard deviation is $0.00065$. Bold marks the
best value in each column.}
\label{tab:ablation}
\end{table*}

\subsection{Component ablations}

Table~\ref{tab:ablation} removes each fitted component, retrains the model, and
ranks the result on the pool used in Table~\ref{tab:main}. In this original
run, the deployed configuration is best at $8.43$ and every removal ranks
worse.

Removing kernel ridge causes the largest direction error: Pearson falls from
$0.256$ to $0.190$ and log fold-change Spearman from $0.445$ to $0.360$.
Removing per-gene ridge is next; removing the neural model has a smaller
but resolved cost.

The magnitude model is a trade-off. Removing it improves mean absolute error
from $0.0814$ to $0.0732$ but reduces composite and Pearson, ranking $8.71$
against the deployed $8.43$.
In the fresh rebuild, its removal ties the full model at $8.43$ and improves
MAE to $0.0730$.

Source-removal experiments refit the full model without each source profile.
Removing KOLF worsens average rank from $8.43$ to $10.43$; removing the
external profile gives $13.43$. Both profiles improve the full configuration's
average rank (Appendix~\ref{app:additional-stability}).

\subsection{Data additions and training-size sensitivity}
\label{sec:data-value}

We measure a candidate dataset's value by adding it and retraining.
The last two blocks of Table~\ref{tab:ablation} add perturbations from foreign
cell lines and restrict perturbations from H1.

Every addition worsens average rank and reduces composite by $0.016$ to
$0.043$ under the tested profile-averaging strategy. Coverage alone does not
explain this result: CD4$^+$ T-cell data contain 269 of the 300 perturbations
and cause the largest single-dataset reduction. These additions reduce
differential-expression-count Spearman from $0.611$ to $0.534$ with VIPerturb,
$0.346$ with CD4$^+$ and $0.323$ with both, while Pearson and log fold-change
Spearman change little. They degrade the predicted count
of responding genes, not response direction. The supplementary lines instead
reduce Pearson from $0.256$ to $0.176$. Mean absolute error improves in every
row, showing why that metric is insufficient alone.

Restricting H1 training perturbations also hurts: average rank is $8.43$ with
150, $9.14$ with 100, $13.43$ with 25, and $14.29$ with 50. The single nested
draw does not support a slope estimate. Composite alone reverses part of this
ordering: 100 perturbations score $0.2152$ against $0.2094$ for 150, despite
having the worst mean absolute error of the twelve configurations.

Three independent, fully retrained subsets at each size give mean ranks
$13.19$, $12.10$, and $9.86$ for 25, 50, and 100 H1 perturbations, versus
$8.43$ with all 150. Mean Pearson increases from $0.166$ through $0.201$
and $0.242$ to $0.257$. This supports improvement across these tested sizes,
while overlapping individual draws explain why the original 25/50 ordering
is not stable (Appendix~\ref{app:additional-stability}).

\subsection{Response-direction and magnitude diagnostics}
\label{sec:where-error}

Separate direction and magnitude predictions allow us to substitute the true
value of one factor at a time (Table~\ref{tab:oracle}).

\begin{table}[!t]
\centering
\footnotesize
\setlength{\tabcolsep}{4pt}
\begin{tabular}{lcc}
\toprule
Prediction & Proxy discrim. & Pearson \\
\midrule
as predicted                        & 0.610 & 0.279 \\
predicted direction, true magnitude & 0.684 & 0.279 \\
true direction, predicted magnitude & 0.932 & 1.000 \\
true direction, true magnitude      & 1.000 & 1.000 \\
\bottomrule
\end{tabular}
\caption{Substituting the true direction or true magnitude. Discrimination is
a pseudobulk proxy, not the scored metric. Pearson is invariant to positive
rescaling, so it equals one whenever the direction is exact; only the
discrimination column speaks to magnitude.}
\label{tab:oracle}
\end{table}

Perfect magnitude adds $0.074$ discrimination; perfect direction adds
$0.322$, about $4.4$ times more. Direction is the binding constraint. The
magnitude prediction correlates with the true value ($r=0.673$) but spans a
factor of $4.8$ where the truth spans $18$. Training-range clipping contributes
to this compression, which requires per-perturbation rather than global
calibration.

Per-perturbation discrimination ranges from $0.110$ to $1.000$ and DES from
$0.000$ to $0.679$; eight perturbations have negative Pearson and two have
negative log fold-change Spearman. Splitting each diagnostic at its median
over the test split, 27 perturbations are above the median on every
one, 23 are below it on every one, and 20 separate direction from gene
selection.

Post-hoc sweeps confirm metric disagreement. Increasing the global response
scale from $0.06$ to $0.65$ raises composite from $0.159$ to $0.223$, while
mean absolute error worsens sevenfold and Pearson falls from $0.260$ to
$0.227$. Average rank remains between $8.43$ and $8.86$ from $0.10$ to $0.65$.
The deployed $0.13$ has the best swept rank, but the margin is not decisive.
For the direct/neural mixture, $30\%$, $40\%$, and $50\%$ neural weight tie at
$8.43$ (Appendices M and N).

\paragraph{Construction-statistic sensitivity.} Recomputing the control
normalization median and clipping ceiling from the 38,176 provided control
cells only retains average rank $8.43$. Every metric changes by less than
$0.003$ in the rebuilt official run, including Pearson $0.2570$ to $0.2569$
(Appendix~\ref{app:construction-sensitivity}).
\section{Discussion and Conclusion}

\paragraph{Model size and ranking.} Our compact model obtains the
lowest average rank among twenty-seven systems, ahead of two substantially
larger systems, by a margin we read as non-separation
(Section~\ref{sec:main-comparison}). Its largest learned components are three neural
networks of $183{,}072$ parameters each and $2{,}712{,}000$ kernel ridge
coefficients from one closed-form solve, and it needs no single-cell
pretraining corpus.

The small size has two benefits. The model is cheap to iterate on: every
configuration in Table~\ref{tab:ablation} is retrained from scratch rather
than fine-tuned, so a design choice can be changed and rescored directly. It
is also easier to interpret, because its components are fitted separately.
Removing one and rescoring shows what that component contributed to each of
the seven metrics.

\paragraph{Measuring the value of data.} Adding responses from foreign cell
lines degraded the predicted count of responding genes or, for the
supplementary lines, response direction (Section~\ref{sec:data-value}). The architecture
turns that observation into a measurement: because the model consumes
measured responses directly and is retrained from scratch, a candidate
dataset can be added and the resulting change on every metric attributed to
that dataset alone.

This is the quantity a training curriculum needs. Deciding what a larger model
should pretrain on is a question about each candidate corpus's value for a
given task, which a system trained end to end on a pooled corpus cannot easily
recover.

\paragraph{Remaining error.} Of 100 test perturbations, 27 are above
the test-set median on every diagnostic and 23 are below it on every one. The
other 50 divide among four mixed groups, including 20 for which response
direction and gene selection disagree (Appendix L). That dissociation places
some of the remaining error in the differential-expression heads rather than
the direct and neural models. The monotonic response of the composite to a
deployment constant (Appendix M) also shows why benchmarks should report all
metrics.

\paragraph{Limitations.} One global scale cannot represent per-perturbation
magnitudes. The model also requires a measured response in at least one cell
line other than the target; performance without one is untested. The
data-addition result concerns averaging into the external profile, not every
way of integrating data from other cell lines. Published systems can be
compared only on H1.

\paragraph{Reproducibility.} All data are public. No measured
held-out response informs any fitted component, and ablations and sweeps are
post-hoc. A rebuild from public data on different hardware reproduces the
average rank of $8.43$ (Appendix~\ref{app:additional-evaluation}).

\section*{Acknowledgments}
We are grateful to Rong Wei, Alexander Avdoshkin, Ziyi Zhuang, and Ziyu Chen for contributing to this work.
We thank Leonid Klarov for providing the computing infrastructure used in this study.
Igor Molybog was supported by the National Science Foundation NRT-AI~2244574.
We used computing resources through allocation CIS240027 from the Advanced
Cyberinfrastructure Coordination Ecosystem: Services \& Support (ACCESS)
program, supported by National Science Foundation grants 2138259, 2138286,
2138307, 2137603, and 2138296.
We gratefully acknowledge technical support and advanced computing resources
from University of Hawai`i Information Technology Services -- Research
Cyberinfrastructure, funded in part by National Science Foundation CC* awards
2201428 and 2232862.

NPC Labs provided computational resources through the B3-IQ infrastructure
platform.

\bibliography{refs}

\appendix
\renewcommand{\thetable}{S\arabic{table}}
\renewcommand{\thefigure}{S\arabic{figure}}
\setcounter{table}{0}
\setcounter{figure}{0}

\section{Evaluation metrics}
\label{app:metrics}

The main paper lists seven metrics computed over predicted and true gene
expression vector distributions. This section defines each.

\begin{itemize}
\item \textbf{Differential expression score (DES)}: calls significant genes in the predicted and true populations with a Wilcoxon rank-sum test at a Benjamini--Hochberg false discovery rate of $0.05$, ranks them by absolute log fold-change, and reports the overlap between the two significant-gene sets, with the set size fixed to the number of true significant genes.
\item \textbf{Perturbation discrimination score (PDS)}: computes the predicted and true response for every perturbation, excluding the target gene's own coordinate, measures the $L_1$ distance from a predicted response to every true response, and reports the rank of the correct match; $1$ means the correct match is always closest, and about $0.5$ is the expectation under random guessing.
\item \textbf{Mean absolute error (MAE)}: the per-gene absolute difference between predicted and true pseudobulk expression, averaged over all genes and perturbations, with lower values better.
\item \textbf{Pearson response correlation}: the Pearson correlation between the predicted and true responses.
\item \textbf{Spearman correlation of log fold-change}: the Spearman correlation between predicted and true log fold-change, restricted to significant genes.
\item \textbf{Spearman correlation of differential-expression count}: the Spearman correlation between the numbers of significant genes predicted and observed per perturbation.
\item \textbf{Area under the precision-recall curve (AUPRC)}: treats true significance as the label and predicted significance as the score, and reports the area under the resulting precision-recall curve, per perturbation.
\end{itemize}

\paragraph{The composite score.} The main paper reports a composite alongside
the seven metrics. It normalizes DES, PDS and MAE against fixed baseline
values $\mathrm{DES}_0=0.106$, $\mathrm{PDS}_0=0.514$ and
$\mathrm{MAE}_0=0.027$, floors each term at zero, and averages the three:
\begin{equation}
\begin{split}
d &= \max\!\left(0,\ (\mathrm{DES}-\mathrm{DES}_0)/(1-\mathrm{DES}_0)\right),\\
s &= \max\!\left(0,\ (\mathrm{PDS}-\mathrm{PDS}_0)/(1-\mathrm{PDS}_0)\right),\\
m &= \max\!\left(0,\ 1-\mathrm{MAE}/\mathrm{MAE}_0\right),\\
\mathrm{Comp.} &= (d+s+m)/3 .
\end{split}
\label{eq:composite}
\end{equation}
The floor on the third term matters for reading every composite in this paper.
The baseline $\mathrm{MAE}_0=0.027$ is the mean absolute error of the
official baseline, and the lowest mean absolute error reached by any
configuration reported here is $0.0434$, at the smallest global scale of
Appendix~\ref{app:scale-sweep}. Hence $m=0$ throughout, and every composite
quoted in this paper is $(d+s)/3$, bounded above by $2/3$. Two consequences
follow. First, the composite is arithmetically insensitive to mean absolute
error across the entire range in which these systems operate, so a
configuration can raise its composite while its mean absolute error degrades
without limit; Appendix~\ref{app:scale-sweep} describes that case. Second, the
composite cannot be used to choose the global response scale, since the only
metric that penalizes scale inflation is the one omitted by the floor operator. This is why
the main paper ranks by average rank over all seven metrics and reports the
composite only for parity with prior work.

\section{Full model definition}
\label{sec:appendix-profiles}

This appendix defines every step of the main paper's Method formally, in the
order of its workflow figure: source profiles, direct model, neural model,
final direction, magnitude and calibration, DE heads and construction.
Appendices~\ref{sec:appendix-hierarchical}--\ref{sec:appendix-construction}
expand single steps, and Appendix~\ref{sec:appendix-constants} lists every
constant.

\subsection{Notation}

There are $G=18{,}080$ genes and $n=150$ H1 training perturbations, indexed by
$i$; $p$ denotes any perturbation to be predicted. For a vector
$\mathbf{v}\in\mathbb{R}^{G}$, its mean absolute value is
$\frac{1}{G}\|\mathbf{v}\|_1$. Two normalizations are used:
\begin{equation}
\mathcal{L}(\mathbf{v})=\frac{\mathbf{v}}{\max(\|\mathbf{v}\|_2,\,10^{-12})},
\label{eq:app-normalizers}
\end{equation}
\begin{equation}
\mathcal{M}(\mathbf{v})=\frac{\mathbf{v}}{\max(\frac{1}{G}\|\mathbf{v}\|_1,\,10^{-8})}.
\end{equation}
$\mathcal{L}$ gives unit $\ell_2$ norm and prepares a vector for cosine
similarity. $\mathcal{M}$ gives unit mean absolute value and turns a response
into a direction. The floors keep a zero vector at zero.

\subsection{Responses and source profiles}

Let $\mathbf{x}_c\in\mathbb{R}^{G}$ be the gene expression vector of cell $c$,
normalized to its dataset's median library size and log-transformed, so every
dataset uses the coordinate system of the evaluation. Each dataset's genes are
mapped onto the $G$-gene H1 panel by symbol, and genes the dataset does not
measure are set to zero rather than imputed. For dataset $d$, let
$\mathcal{P}^{d}_{p}$ be the cells receiving perturbation $p$ and
$\mathcal{C}^{d}$ the control cells. The response of $p$ in $d$ is
\begin{equation}
\boldsymbol{\Delta}^{d}_{p}
=\frac{1}{|\mathcal{P}^{d}_{p}|}\sum_{c\in\mathcal{P}^{d}_{p}}\mathbf{x}_c
-\frac{1}{|\mathcal{C}^{d}|}\sum_{c\in\mathcal{C}^{d}}\mathbf{x}_c .
\label{eq:app-response}
\end{equation}
The prediction target is $\boldsymbol{\Delta}^{\mathrm{H1}}_{p}$. With
$\mathcal{D}_p$ the external datasets that contain $p$, the external profile
is
\begin{equation}
\mathbf{f}^{E}_{p}=
\begin{cases}
\frac{1}{|\mathcal{D}_p|}\sum_{d\in\mathcal{D}_p}\boldsymbol{\Delta}^{d}_{p}, & |\mathcal{D}_p|>0,\\
\mathbf{0}, & |\mathcal{D}_p|=0.
\end{cases}
\label{eq:app-external}
\end{equation}
A dataset that does not measure a gene contributes zero at that coordinate.
A dataset contributes a row for $p$ only when at least 5 cells (Jiang
screens) or 10 cells (Replogle screens) receive $p$. The Jiang files store
Seurat's log-normalized values, which are exponentiated back to normalized
counts before the normalization above is applied.
The KOLF profile standardizes the response against control-cell variability
in the KOLF2.1J screen,
\begin{equation}
f^{K}_{pg}=
\begin{cases}
\left(\bar{x}^{\mathrm{KOLF}}_{pg}-\mu^{\mathrm{KOLF}}_{g}\right)/\sigma^{\mathrm{KOLF}}_{g}, & p\text{ in the screen},\\
0, & \text{otherwise},
\end{cases}
\label{eq:app-kolf}
\end{equation}
where $\bar{x}^{\mathrm{KOLF}}_{pg}$ is the mean of gene $g$ under $p$, and
$\mu^{\mathrm{KOLF}}_{g}$ and $\sigma^{\mathrm{KOLF}}_{g}$ are its mean and
standard deviation across KOLF2.1J control cells. Both profiles are measured
responses, not learned embeddings. Their units differ, which is why they are
kept as two separate views.

\subsection{Direct model}

Suppressing a gene by CRISPR interference lowers that gene itself, so the
coordinate of a profile at the perturbation's own target gene is large by
construction and would dominate its $\ell_2$ norm. For the kernel only, that
coordinate is set to zero; the result is written
$\widetilde{\mathbf{f}}^{\,E}_{p}$ and $\widetilde{\mathbf{f}}^{\,K}_{p}$. The
multi-view kernel between perturbations $p$ and $q$ is
\begin{equation}
K(p,q)=\frac{
\mathcal{L}(\widetilde{\mathbf{f}}^{\,E}_{p})^{\!\top}\mathcal{L}(\widetilde{\mathbf{f}}^{\,E}_{q})
+4\,\mathcal{L}(\widetilde{\mathbf{f}}^{\,K}_{p})^{\!\top}\mathcal{L}(\widetilde{\mathbf{f}}^{\,K}_{q})}{6},
\label{eq:multiview-kernel}
\end{equation}
which weights the KOLF view four times the external view.
Appendix~\ref{sec:appendix-constants} explains the denominator, which only
rescales the kernel.

Let $\mathbf{K}_c\in\mathbb{R}^{n\times n}$ be this kernel on all pairs of
training perturbations, double-centered: its rows and columns are shifted to
mean zero. This is a fixed preprocessing step, not a fitted choice. Let
$\mathbf{k}_{p,c}\in\mathbb{R}^{n}$ hold the kernel values between $p$ and
each training perturbation, centered with the same training means. Let
$\overline{\boldsymbol{\Delta}}\in\mathbb{R}^{G}$ be the mean H1 response over
the training perturbations, and let $\widetilde{\mathbf{y}}_g\in\mathbb{R}^{n}$
collect the centered targets $\Delta^{\mathrm{H1}}_{ig}-\overline{\Delta}_g$.
For each gene $g$, KRR solves
\begin{equation}
\min_{\boldsymbol{\alpha}_g\in\mathbb{R}^{n}}
\left\|\widetilde{\mathbf{y}}_g-\mathbf{K}_c\boldsymbol{\alpha}_g\right\|_2^2
+\lambda_K\,\boldsymbol{\alpha}_g^{\top}\mathbf{K}_c\boldsymbol{\alpha}_g,
\qquad \lambda_K=0.3,
\label{eq:krr-objective}
\end{equation}
and predicts
$\widehat{\Delta}^{\mathrm{KRR}}_{pg}=\overline{\Delta}_g+\mathbf{k}_{p,c}^{\top}\boldsymbol{\alpha}_g$.
The kernel is shared by all genes; each gene has its own coefficient vector.
The per-gene ridge prediction $\widehat{\boldsymbol{\Delta}}^{\mathrm{HR}}_{p}$
is defined in Appendix~\ref{sec:appendix-hierarchical}. The direct model's
direction is
\begin{equation}
\mathbf{d}^{\mathrm{direct}}_{p}
=\mathcal{M}\!\left(0.7\,\mathcal{M}(\widehat{\boldsymbol{\Delta}}^{\mathrm{KRR}}_{p})
+0.3\,\mathcal{M}(\widehat{\boldsymbol{\Delta}}^{\mathrm{HR}}_{p})\right).
\label{eq:direct-direction}
\end{equation}
Appendix~\ref{app:oof-protocol} shows that the KOLF weight, $\lambda_K$ and
the blend weights are supported by out-of-fold evaluation on the training
perturbations.

\subsection{Neural model}

A rank-32 basis $\mathbf{B}\in\mathbb{R}^{32\times G}$ is fitted to the
centered H1 training responses, with mean $\boldsymbol{\mu}\in\mathbb{R}^{G}$,
so each training response has coordinates $\mathbf{z}_i\in\mathbb{R}^{32}$ and
is approximated by $\boldsymbol{\mu}+\mathbf{z}_i\mathbf{B}$. The input
$\boldsymbol{\phi}_p\in\mathbb{R}^{162}$ summarizes the two source profiles and
the ESM2 embedding (Appendix~\ref{sec:appendix-neural-features}). A network
$h_\theta$ with three hidden layers of width 256, layer normalization, SiLU
activations and dropout $0.1$ after the first two hidden layers
($183{,}072$ parameters) predicts the coordinates, and the response is
decoded as
\begin{equation}
\widehat{\boldsymbol{\Delta}}^{\mathrm{NN}}_{p}=\boldsymbol{\mu}+h_\theta(\boldsymbol{\phi}_p)\,\mathbf{B}.
\label{eq:neural-decode}
\end{equation}
The training loss is the mean squared error between $h_\theta(\boldsymbol{\phi}_i)$
and $\mathbf{z}_i$, plus $0.5$ times one minus the mean cosine similarity
between the decoded prediction and $\boldsymbol{\mu}+\mathbf{z}_i\mathbf{B}$.
Three networks, with seeds 42--44, are each trained for 400 full-batch AdamW
updates with learning rate $10^{-3}$, weight decay $10^{-3}$ and gradient-norm
clipping at 5. Their decoded predictions are averaged, giving
$\overline{\widehat{\boldsymbol{\Delta}}}{}^{\mathrm{NN}}_{p}$.

\subsection{Final direction, magnitude and calibration}

The final direction blends the direct and neural models,
\begin{equation}
\mathbf{d}_{p}=\mathcal{M}\!\left(0.7\,\mathbf{d}^{\mathrm{direct}}_{p}
+0.3\,\mathcal{M}(\overline{\widehat{\boldsymbol{\Delta}}}{}^{\mathrm{NN}}_{p})\right),
\label{eq:final-direction}
\end{equation}
and so has mean absolute value one unless it is zero. The magnitude model
gives $a_p>0$ (Appendix~\ref{sec:appendix-magnitude}), and the uncalibrated
response is $\widehat{\boldsymbol{\Delta}}_{p}=a_p\mathbf{d}_{p}$. Let
$\mathcal{Q}$ be the held-out perturbations predicted together, the
validation and test perturbations in the original H1 evaluation. The global
factor is
\begin{equation}
\kappa=\frac{0.13\,|\mathcal{Q}|}{\sum_{q\in\mathcal{Q}}\frac{1}{G}\|\widehat{\boldsymbol{\Delta}}_{q}\|_1},
\qquad
\boldsymbol{\Delta}^{*}_{p}=\kappa\,\widehat{\boldsymbol{\Delta}}_{p},
\label{eq:calibration}
\end{equation}
so the average mean absolute predicted response over $\mathcal{Q}$ is $0.13$.
One factor for all perturbations keeps their relative magnitudes. No measured
held-out response enters $\kappa$.

\subsection{DE heads and construction}

The probability head gives $\pi_{pg}$, the probability that gene $g$ is
differentially expressed under $p$
(Appendix~\ref{sec:appendix-de-probability}). The count head gives
$\widehat{K}^{\mathrm{DE}}_{p}$, the predicted number of differentially
expressed genes (Appendix~\ref{sec:appendix-de-count}).

Construction produces $n_p$ predicted expression vectors for $p$. For vector
$c$, a control cell $s(c)$ is sampled with replacement from the batch required
for that vector, or from all control cells if that batch has none. The
$K_p=\operatorname{clip}(\operatorname{round}(4\widehat{K}^{\mathrm{DE}}_{p}),1,G)$
genes with the highest $\pi_{pg}$ receive responder probabilities that
decrease linearly from $1$ to $0.1$ in rank order; every other gene receives
$1/n_p$. Independent Bernoulli draws give responder indicators
$R_{pcg}\in\{0,1\}$, and one responder is forced for a gene that receives
none, so $m_{pg}=\sum_c R_{pcg}\ge 1$. The predicted expression vector is
\begin{equation}
\widehat{x}_{pcg}=\operatorname{clip}\!\left(x_{s(c)g}+R_{pcg}\,\frac{n_p}{m_{pg}}\,\Delta^{*}_{pg},\;0,\;U\right).
\label{eq:construction}
\end{equation}
Before clipping, the mean change over the $n_p$ vectors is exactly
$\Delta^{*}_{pg}$ (Appendix~\ref{sec:appendix-construction}). Control
expression is normalized with the median library size of the evaluation file,
and $U$ is the largest normalized value in that file plus $1.3$.
Appendix~\ref{app:construction-sensitivity} recomputes both statistics from
control cells only.

\section{Per-gene ridge regression}
\label{sec:appendix-hierarchical}

This appendix gives the complete objective for the per-gene ridge regression. For H1 training perturbation $i$ and gene $g$, let
\begin{equation}
\mathbf{x}_{ig}
=
\begin{bmatrix} f^{E}_{ig} \\ f^{K}_{ig}\end{bmatrix},
\qquad
\Delta_{ig}
=
\left(\boldsymbol{\Delta}^{\mathrm{H1}}_{i}\right)_g .
\end{equation}
Genes are grouped by the agreement between their external and KOLF profiles and by the imbalance of their source-specific variances: genes are ranked by the correlation of their two source values across training perturbations and split into four quartile bins, then further split by whether their external and KOLF variances differ by more than a median-split threshold, giving up to eight groups. Each group $z$ supplies a shared coefficient prior $\boldsymbol{\mu}_{z}$, computed as the group's own unregularized least-squares fit. The coefficients of gene $g$ solve
\begin{equation}
\begin{split}
\widehat{\boldsymbol{\beta}}_g
=
\operatorname*{argmin}_{\boldsymbol{\beta}\in\mathbb{R}^{2}}
\Big[
&\sum_{i=1}^{n}\left(\Delta_{ig}-\mathbf{x}_{ig}^{\top}\boldsymbol{\beta}\right)^{2}
+
s_g\lambda_R\|\boldsymbol{\beta}\|_2^{2}\\
&+
s_g\rho\left\|\boldsymbol{\beta}-\boldsymbol{\mu}_{z(g)}\right\|_2^{2}
\Big],
\end{split}
\end{equation}
where $s_g$ adapts the penalty to the input scale of gene $g$ (the mean diagonal of its $2\times 2$ cross-product matrix), $z(g)$ is the group of gene $g$, $\lambda_R=0.001$, and $\rho=0.3$. This is a standard ridge objective with an additional quadratic term pulling $\boldsymbol{\beta}$ toward the coefficients of similarly behaved genes; it reduces to ordinary per-gene ridge regression when $\rho=0$. For perturbation $p$, the prediction for gene $g$ is
\begin{equation}
\widehat{\Delta}^{\mathrm{HR}}_{pg}
=
\begin{bmatrix} f^{E}_{pg} \\ f^{K}_{pg}\end{bmatrix}^{\!\top}
\widehat{\boldsymbol{\beta}}_g .
\end{equation}
This partial pooling stabilizes per-gene coefficients when only 150 H1 training perturbations are available: a gene whose own data poorly constrain $\boldsymbol{\beta}$ borrows strength from genes with a similar cross-source relationship.

\section{Neural model input features}
\label{sec:appendix-neural-features}

The neural model's input has 162 standardized dimensions. This appendix gives the exact composition. For each source profile ($\mathbf{f}^{E}_p$ and $\mathbf{f}^{K}_p$), the input contains: its 32 projections onto the response basis $\mathbf{B}\in\mathbb{R}^{32\times G}$ fitted to the centered H1 training responses, computed from the profile scaled to unit $\ell_2$ norm; 9 distribution summaries of the unscaled profile (mean, standard deviation, mean absolute value, root mean square, the 50th/90th/99th percentile of its absolute value, and the fractions of entries positive and negative); and 24 fixed random-sketch features, the projection of the unit-norm profile onto 24 random $\pm1$ directions scaled by $1/\sqrt{24}$ and fixed before training (seeds 7100 for the external and 7101 for the KOLF profile). This gives $32+9+24=65$ dimensions per source, $130$ dimensions for the two sources together. The ESM2 embedding of the target gene contributes a further 32 dimensions, a principal component projection fitted on the H1 training perturbations. The concatenated $130+32=162$-dimensional vector is standardized (zero mean, unit variance per dimension) using statistics computed on the H1 training perturbations before being passed to the network of the main paper.

\section{Response magnitude prediction}
\label{sec:appendix-magnitude}

A centered kernel ridge regression predicts the logarithm of the mean
absolute response, and the prediction is clipped and exponentiated. The
magnitude target of H1 training perturbation $i$ is
\begin{equation}
u_i
=
\log\!\left[\max\!\left(\frac{1}{G}\sum_{g=1}^{G}\left|\Delta^{\mathrm{H1}}_{ig}\right|,\;\varepsilon\right)\right].
\end{equation}
Here $\varepsilon=10^{-8}$. Define
$\mathbf{r}_p=\mathcal{L}([\mathcal{L}(\mathbf{f}^{E}_p);
\mathcal{L}(\mathbf{f}^{K}_p)])$, where
$\mathcal{L}(\mathbf{v})=\mathbf{v}/\max(\|\mathbf{v}\|_2,10^{-12})$.
With $\widehat{u}_p$ the centered kernel ridge prediction from the cosine
kernel of these representations, the magnitude is
\begin{equation}
a_p
=
\exp\!\left[\operatorname{clip}\!\left(\widehat{u}_p,\,Q_{0.05}(\mathbf{u}),\,Q_{0.95}(\mathbf{u})\right)\right],
\end{equation}
where $Q_{0.05}(\mathbf{u})$ and $Q_{0.95}(\mathbf{u})$ are the 5th and 95th percentiles of the training magnitude targets $\mathbf{u}=(u_1,\dots,u_n)$.

\section{Differential-expression probability weights}
\label{sec:appendix-de-probability}

The predicted probability that gene $g$ is differentially expressed for
perturbation $p$ is a similarity-weighted average of training labels,
$\pi_{pg}=\sum_{i\in\mathcal{N}_p}w_{pi}\,y^{\mathrm{DE}}_{ig}$. The neighbor
set $\mathcal{N}_p$ contains the 120 H1 training perturbations with the
highest cosine similarity to $\mathbf{r}_p$, and the weights are a
temperature-scaled softmax over those similarities:
\begin{equation}
w_{pi}
=
\frac{\exp\!\left(\mathbf{r}^{\top}_p\mathbf{r}_i/0.1\right)}
{\displaystyle\sum_{j\in\mathcal{N}_p}\exp\!\left(\mathbf{r}^{\top}_p\mathbf{r}_j/0.1\right)},
\qquad
i\in\mathcal{N}_p.
\end{equation}
The temperature of $0.1$ concentrates the average on similar perturbations
without reducing it to a single nearest perturbation. The deployed head
selects 120 neighbors from all 150 H1 training perturbations. The five-fold
out-of-fold probabilities used to train the count head in
Appendix~\ref{sec:appendix-de-count} use the same formula, with the remaining
four folds as the neighbor pool.

\section{Differential-expression count features}
\label{sec:appendix-de-count}

The count head predicts $\log(1+K^{\mathrm{DE}}_p)$ from summary statistics of the DE probabilities, a prevalence-adjusted version of them, and the source profiles. This appendix gives the exact feature vector and the decoding formula. Let $\mathcal{S}(\mathbf{v})$ denote the fixed summary operator
\begin{equation}
\begin{split}
\mathcal{S}(\mathbf{v})
=\ &
\Big[\bar v,\ \sigma_v,\ \overline{|v|},\ \sqrt{\overline{v^2}},\\
&\ Q_{0,.01,.05,.10,.25,.50,.75,.90,.95,.99,1}(\mathbf{v}),\\
&\ \tau_{.01}(\mathbf{v}),\ \tau_{.05}(\mathbf{v}),\ \tau_{.10}(\mathbf{v})\Big],
\end{split}
\end{equation}
where $\bar v$, $\sigma_v$, $\overline{|v|}$, and $\sqrt{\overline{v^2}}$ are the mean, standard deviation, mean absolute value, and root mean square of $\mathbf{v}$; $Q_{(\cdot)}(\mathbf{v})$ are the eleven listed quantiles; and $\tau_c(\mathbf{v})=\frac{1}{G}\sum_g \mathbb{I}[|v_g|>c]$ is the fraction of entries exceeding threshold $c$. This gives $\mathcal{S}(\mathbf{v})\in\mathbb{R}^{18}$.

Let $\pi_0$ denote the mean fraction of significant labels in the H1 training set, and let $T_{\pi_0}$ be the entrywise prevalence adjustment
\begin{equation}
T_{\pi_0}(u)=\frac{u}{w_{\pi_0}-(w_{\pi_0}-1)u},
\qquad
w_{\pi_0}=\frac{1-\pi_0}{\pi_0}.
\end{equation}
This fixed prevalence transformation gives the count regressor a second view
of each probability under the empirical class imbalance. It is used as an
input feature, not reported as a calibrated posterior. The complete feature
vector for perturbation $p$ is
\begin{equation}
\begin{split}
\boldsymbol{\psi}_p
=\ &
\Big[\mathcal{S}(\boldsymbol{\pi}_p),\
\mathcal{S}\!\left(T_{\pi_0}(\boldsymbol{\pi}_p)\right),\
\mathcal{S}(\mathbf{f}^{E}_p),\\
&\ \mathcal{S}(\mathbf{f}^{K}_p),\
\mathcal{S}(\mathbf{f}^{E}_p+\mathbf{f}^{K}_p),\
\mathbf{v}_p\Big],
\end{split}
\end{equation}
where $\mathbf{v}_p\in\{0,1\}^2$ indicates whether the external and KOLF profiles of perturbation $p$ are available (nonzero), giving $\boldsymbol{\psi}_p\in\mathbb{R}^{92}$. The count head is fitted on the out-of-fold probabilities of Appendix~\ref{sec:appendix-de-probability} rather than the deployed head's probabilities, so that each probability estimate excludes the perturbation's own labels. The prevalence adjustment uses all H1 training labels. With $\mathcal{R}$ the extremely randomized trees regressor of the main paper, the decoded count is
\begin{equation}
\widehat{K}^{\mathrm{DE}}_{p}
=
\operatorname{clip}\!\left[\exp\!\left(\mathcal{R}(\boldsymbol{\psi}_p)\right)-1,\;1,\;G\right].
\end{equation}

\section{Construction of predicted gene expression vectors}
\label{sec:appendix-construction}

This appendix proves that construction preserves the predicted response on average. With $\widehat{K}^{\mathrm{DE}}_p$ the count-head prediction of Appendix~\ref{sec:appendix-de-count}, the number of high-priority genes for perturbation $p$ is
\begin{equation}
K_p
=
\operatorname{clip}\!\left(\operatorname{round}\!\left(4\,\widehat{K}^{\mathrm{DE}}_{p}\right),\,1,\,G\right).
\end{equation}
Before clipping, the mean shift applied across the $n_p$ constructed gene expression vectors of perturbation $p$ equals the calibrated response exactly, for every sampled responder mask:
\begin{equation}
\frac{1}{n_p}\sum_{c=1}^{n_p}R_{pcg}\,\frac{n_p}{m_{pg}}\,\Delta^{*}_{pg}
=
\Delta^{*}_{pg},
\end{equation}
where $R_{pcg}$ is one if vector $c$ receives gene $g$'s response and zero otherwise, and $m_{pg}=\sum_cR_{pcg}$ is the responder count. This holds because $R_{pcg}$ sums to $m_{pg}$ over $c$ by definition, so the compensation factor $n_p/m_{pg}$ exactly cancels the fraction of gene expression vectors that receive the shift; it does not rely on $R_{pcg}$ taking any particular realized values, only on $m_{pg}>0$, which the forced-responder rule guarantees.

\section{Complete hyperparameter list}
\label{sec:appendix-constants}

This appendix lists the constants governing the model, including those specific to each sub-component of the method and the random seeds.

The implemented multi-view kernel divides by $6$ while its weights sum
to $5$, a normalization inherited from an earlier version that included a third
source. The value is not a free parameter and does not need re-deriving:
scaling the kernel by any positive constant is exactly equivalent to scaling
the ridge penalty $\lambda_K$ by the same constant, so only their ratio
affects the fitted model. Appendix~\ref{app:method-invariants} verifies this
equivalence numerically on the released implementation, comparing
denominator $6$ with $\lambda_K=0.3$ against denominator $5$ with
$\lambda_K=0.36$. Since $\lambda_K$ is itself set on training data
(Appendix~\ref{app:oof-protocol}), only their ratio is identified, and the
denominator $6$ is a fixed convention.

\begin{table}[ht]
\centering
\small
\begin{tabular}{lr}
\toprule
Constant & Value \\
\midrule
Min.\ cells per profile, Jiang / Replogle & 5 / 10 \\
Source weights, external : KOLF & 1 : 4 \\
Kernel normalization total & 6 \\
Kernel ridge penalty $\lambda_K$ & 0.3 \\
Per-gene ridge penalties $\lambda_R$, $\rho$ & 0.001, 0.3 \\
Per-gene ridge solve jitter & $10^{-8}$ \\
Direct blend, kernel : per-gene ridge & 0.70 : 0.30 \\
Final blend, direct : neural & 0.70 : 0.30 \\
Response basis rank & 32 \\
ESM2 principal components & 32 \\
Neural input dimension, parameters & 162, 183{,}072 \\
Neural hidden layers, dropout & 3 $\times$ 256, 0.1 \\
Neural updates, seeds & 400; 42--44 \\
Neural learning rate, weight decay & $10^{-3}$, $10^{-3}$ \\
Gradient-norm clip, cosine loss weight & 5, 0.5 \\
Sketch directions per source & 24 \\
Sketch seeds, external / KOLF & 7100 / 7101 \\
Magnitude ridge penalty, clip range & 1.0, 5th--95th pct.\ \\
Neighbors averaged, temperature & 120, 0.1 \\
DE head fold seed & 44 \\
Count regressor trees, leaf size & 750, 8 \\
Count regressor max.\ feature fraction & 0.7 \\
Count regressor seeds, fold $k$ / final & $100+k$ / 991 \\
Responder count multiplier & 4 \\
Minimum selected-gene responder prob.\ & 0.1 \\
Global mean absolute response & 0.13 \\
Clipping ceiling offset & 1.3 \\
Response-construction seed & 0 \\
\bottomrule
\end{tabular}
\caption{Constants governing the model, including the random seeds. This is a
configuration table, not a scored split; all supervised fits use H1 training
outcomes only.}
\end{table}

\section{Benchmark construction}
\label{sec:appendix-benchmark}

The benchmark scores predictions against single-cell gene expression vectors
from the H1 human embryonic stem cell line. This section gives the construction
detail omitted from the main text. Perturbations were introduced by CRISPR
interference with one construct carrying two guide RNAs per target gene, covering 300 perturbations
with roughly 1{,}000 cells profiled per perturbation at a sequencing depth
above 50{,}000 unique molecular identifiers per cell
\citep{arcinstitute2025behind}. The 300 perturbations were stratified by the
number of differentially expressed genes and by the number of high-quality
cells recovered, then partitioned into 150 training, 50 validation, and 100
test perturbations \citep{roohani2025turingtest,arcinstitute2025behind}. We
confirmed by direct inspection that no perturbation appears in more than one
split. The files share one set of control cells: the 38{,}176 control cells in
the test file have the same barcodes as those in the training and validation
files.

\section{Scoring noise across response seeds}
\label{app:seed-variance}

This is scoring variation conditional on a fixed fitted model, not an
inferential significance threshold. The
identical fitted model was rescored four times, varying only the seed of the
responder sampling; all data, coefficients and constants are unchanged.
Standard deviations are sample standard deviations ($n = 4$).

\begin{table}[ht]
\centering
\small
\setlength{\tabcolsep}{3pt}
\begin{tabular}{lcccc}
\toprule
Metric & \multicolumn{2}{c}{Test} & \multicolumn{2}{c}{Validation} \\
\cmidrule(lr){2-3}\cmidrule(lr){4-5}
 & mean & sd & mean & sd \\
\midrule
DES                      & 0.22935 & 0.00155 & 0.23822 & 0.00130 \\
PDS                      & 0.75090 & 0.00120 & 0.75380 & 0.00130 \\
MAE                      & 0.08145 & 0.00003 & 0.07741 & 0.00006 \\
Sp.\ \#DEG               & 0.61109 & 0.00206 & 0.66506 & 0.00437 \\
Sp.\ LFC                 & 0.44647 & 0.00230 & 0.46446 & 0.00270 \\
AUPRC                    & 0.24643 & 0.00006 & 0.26503 & 0.00014 \\
Pearson $\Delta$         & 0.25547 & 0.00012 & 0.28264 & 0.00017 \\
Composite                & 0.20848 & 0.00065 & 0.21377 & 0.00112 \\
\bottomrule
\end{tabular}
\caption{Held-out test- and validation-split scoring noise over four response
seeds (0, 7, 99, 2024), after fitting and configuration were fixed.}
\end{table}

\section{Per-perturbation distribution and failure modes}
\label{app:per-perturbation}

Table~\ref{tab:per-perturbation} gives the distribution of the deployed model's per-perturbation metrics over the 100 held-out test perturbations.

\begin{table}[ht]
\centering
\small
\setlength{\tabcolsep}{4pt}
\begin{tabular}{lccccc}
\toprule
Metric & mean & min & q25 & q75 & max \\
\midrule
PDS              & 0.752 & 0.110 & 0.617 & 0.960 & 1.000 \\
DES              & 0.230 & 0.000 & 0.050 & 0.378 & 0.679 \\
MAE $\downarrow$ & 0.081 & 0.016 & 0.037 & 0.112 & 0.230 \\
Sp.\ LFC         & 0.445 & $-0.039$ & 0.288 & 0.579 & 0.943 \\
AUPRC            & 0.246 & 0.001 & 0.021 & 0.425 & 0.752 \\
Pearson $\Delta$ & 0.256 & $-0.071$ & 0.057 & 0.403 & 0.843 \\
\bottomrule
\end{tabular}
\caption{Per-perturbation spread on the held-out test split, six of the seven
metrics. Differential-expression-count Spearman is omitted because it is defined as a
correlation \emph{across} perturbations, between predicted and observed
counts of significant genes, and so takes a single value ($0.611$) for the
split rather than one per perturbation.}
\label{tab:per-perturbation}
\end{table}

Grouping the same 100 perturbations by which capabilities succeed, taking
response direction from Pearson, gene selection from DES, and
discriminability from PDS, and splitting each at its own median over the test
split, gives: all three above median, 27; all three below median, 23; discriminable but wrong in direction and
gene set, 17; the other combinations, 13; gene set correct but direction wrong, 10; direction
correct but gene set wrong, 10. The last two categories are the 20
perturbations on which the direction model and the gene-selection heads
dissociate. The ``discriminable but wrong in direction and gene set'' category illustrates a limitation of the
discrimination metric on its own: a prediction can be distinguishable from the
responses of other perturbations while being wrong in both direction and
content. Because the splits are at the median, the groups describe relative
performance within these 100 perturbations, not absolute adequacy. Their
membership depends on the thresholds; the groups are descriptive diagnostics.

\section{Global response scale, full sweep}
\label{app:scale-sweep}

\begin{table}[ht]
\centering
\small
\setlength{\tabcolsep}{2pt}
\begin{tabular}{lccccc}
\toprule
Scale & \makecell{Rank\\of 27 $\downarrow$} & DES & PDS & MAE $\downarrow$ & Comp. \\
\midrule
\multicolumn{6}{l}{\emph{Test split}} \\
0.06        & 11.00 & 0.2194 & 0.6837 & \textbf{0.0434} & 0.1587 \\
0.10        & 8.71 & 0.2284 & 0.7421 & 0.0648 & 0.2021 \\
0.13 (deployed) & \textbf{8.43} & 0.2295 & 0.7522 & 0.0814 & 0.2094 \\
0.20        & 8.71 & 0.2336 & 0.7565 & 0.1192 & 0.2139 \\
0.30        & 8.86 & 0.2394 & 0.7573 & 0.1693 & 0.2166 \\
0.45        & 8.71 & 0.2467 & 0.7577 & 0.2363 & 0.2196 \\
0.65        & 8.71 & \textbf{0.2481} & \textbf{0.7611} & 0.3154 & \textbf{0.2225} \\
\addlinespace[2pt]
\multicolumn{6}{l}{\emph{Validation split}} \\
0.10        & n/a & 0.2340 & 0.7420 & \textbf{0.0618} & 0.2041 \\
0.13 (deployed) & n/a & 0.2394 & 0.7556 & 0.0774 & 0.2154 \\
0.20        & n/a & 0.2441 & 0.7724 & 0.1133 & 0.2287 \\
0.30        & n/a & 0.2495 & 0.7788 & 0.1613 & 0.2351 \\
0.45        & n/a & \textbf{0.2556} & \textbf{0.7828} & 0.2259 & \textbf{0.2401} \\
\bottomrule
\end{tabular}
\caption{Post-hoc held-out test- and validation-split global response scale
sweep, with absolute values on all seven metrics.
Rank is the average rank over the seven metrics against the twenty-six
published entries, the same scale as the main paper's tables. It is given for
the test split only, because the published entries are test-split results, so no
comparable rank exists for validation, marked ``n/a''. Composites rise
monotonically with scale on both splits, test $0.1587$ to $0.2225$ and
validation $0.2041$ to $0.2401$, while mean absolute error degrades by a factor
of seven on test and almost four on validation. The two are consistent because the composite's
mean-absolute-error term is floored at zero everywhere in this range
\eqref{eq:composite}, so the composite cannot register that cost.
Average rank, which can, stays within $0.43$ of the deployed value for every
scale from $0.10$ upward. Bold marks the best value within a block. Continued in the following table with the remaining four metrics.}
\label{tab:heldout-scale-sweep}
\end{table}

\begin{table}[ht]
\ContinuedFloat
\centering
\small
\setlength{\tabcolsep}{2pt}
\begin{tabular}{lcccc}
\toprule
Scale & \makecell{Sp.\\\#DEG} & \makecell{Sp.\\LFC} & AUPRC & \makecell{Pear.\\$\Delta$} \\
\midrule
\multicolumn{5}{l}{\emph{Test split}} \\
0.06        & 0.6097 & 0.4351 & 0.2424 & \textbf{0.2602} \\
0.10        & \textbf{0.6140} & 0.4427 & 0.2458 & 0.2581 \\
0.13 (deployed) & 0.6110 & 0.4446 & 0.2465 & 0.2556 \\
0.20        & 0.6115 & \textbf{0.4460} & \textbf{0.2466} & 0.2500 \\
0.30        & 0.6119 & 0.4452 & 0.2463 & 0.2430 \\
0.45        & 0.6131 & 0.4423 & 0.2460 & 0.2351 \\
0.65        & 0.6126 & 0.4377 & 0.2458 & 0.2274 \\
\addlinespace[2pt]
\multicolumn{5}{l}{\emph{Validation split}} \\
0.10        & 0.6625 & 0.4594 & 0.2651 & \textbf{0.2850} \\
0.13 (deployed) & 0.6610 & 0.4616 & \textbf{0.2652} & 0.2825 \\
0.20        & 0.6702 & \textbf{0.4636} & 0.2649 & 0.2764 \\
0.30        & \textbf{0.6730} & 0.4629 & 0.2642 & 0.2691 \\
0.45        & 0.6723 & 0.4602 & 0.2637 & 0.2604 \\
\bottomrule
\end{tabular}
\caption{Continued, with the remaining four metrics, same scales and splits.}
\end{table}

Table~\ref{tab:heldout-scale-sweep} reports a post-hoc sweep of the deployment constant, to show how the
seven metrics respond to it. It is a diagnostic, not a selection procedure: the
training-only evidence for the deployed value is the H1 out-of-fold analysis of
Appendix~\ref{app:oof-cell-construction}, which uses no held-out expression.
The two analyses agree on the shape of the trade-off. Raising the scale improves
differential expression and discrimination at the expense of mean absolute error and
response Pearson, and the trade-off becomes sharply unfavorable above the
deployed value.

\FloatBarrier

\section{Direct and neural mixture, full sweep}
\label{app:blend-sweep}

\begin{table}[ht]
\centering
\small
\setlength{\tabcolsep}{2pt}
\begin{tabular}{lccccc}
\toprule
Neural & \makecell{Rank\\of 27 $\downarrow$} & DES & PDS & MAE $\downarrow$ & Comp. \\
\midrule
\multicolumn{6}{l}{\emph{Test split}} \\
$0\%$        & 8.71 & 0.2244 & 0.7493 & 0.0821 & 0.2055 \\
$10\%$       & 8.57 & 0.2262 & 0.7502 & 0.0819 & 0.2068 \\
$20\%$       & 8.57 & 0.2277 & \textbf{0.7522} & 0.0817 & 0.2088 \\
$30\%$ (deployed)& \textbf{8.43} & 0.2295 & \textbf{0.7522} & 0.0814 & \textbf{0.2094} \\
$40\%$       & \textbf{8.43} & 0.2307 & 0.7499 & 0.0811 & 0.2083 \\
$50\%$       & \textbf{8.43} & 0.2313 & 0.7481 & 0.0808 & 0.2073 \\
$100\%$      & 9.43 & \textbf{0.2385} & 0.7313 & \textbf{0.0794} & 0.1984 \\
\addlinespace[2pt]
\multicolumn{6}{l}{\emph{Validation split}} \\
$0\%$        & n/a & 0.2317 & 0.7492 & 0.0782 & 0.2082 \\
$10\%$       & n/a & 0.2351 & 0.7500 & 0.0779 & 0.2100 \\
$20\%$       & n/a & 0.2344 & 0.7520 & 0.0777 & 0.2111 \\
$30\%$ (deployed)& n/a & 0.2394 & 0.7556 & 0.0774 & 0.2154 \\
$40\%$       & n/a & 0.2376 & 0.7552 & 0.0771 & 0.2145 \\
$50\%$       & n/a & 0.2402 & \textbf{0.7580} & 0.0768 & \textbf{0.2174} \\
$100\%$      & n/a & \textbf{0.2493} & 0.7376 & \textbf{0.0755} & 0.2068 \\
\bottomrule
\end{tabular}
\caption{Post-hoc held-out test- and validation-split direct/neural mixture
sweep. Both branches are necessary: either alone
is worse than any mixture between $10\%$ and $50\%$. Rank is against the twenty-six published entries, test split only, as in the
previous table; no comparable rank exists for validation, marked ``n/a''. The
deployed $30\%$ was fixed before held-out scoring; in this post-hoc diagnostic
it is joint-best on that scale, tied with $40\%$ and $50\%$ at $8.43$, and
attains the largest test composite. The three cannot be separated at the
resolution the data support. Bold marks the best value within a block.
Continued in the following table with the remaining four metrics.}
\label{tab:blend-sweep}
\end{table}

\begin{table}[htb]
\ContinuedFloat
\centering
\small
\setlength{\tabcolsep}{2.6pt}
\begin{tabular}{lcccc}
\toprule
Neural & \makecell{Sp.\\\#DEG} & \makecell{Sp.\\LFC} & AUPRC & \makecell{Pear.\\$\Delta$} \\
\midrule
\multicolumn{5}{l}{\emph{Test split}} \\
$0\%$        & 0.6110 & 0.4221 & 0.2445 & 0.2428 \\
$10\%$       & 0.6126 & 0.4317 & 0.2450 & 0.2484 \\
$20\%$       & 0.6096 & 0.4381 & 0.2457 & 0.2528 \\
$30\%$ (deployed)& 0.6110 & 0.4446 & 0.2465 & 0.2556 \\
$40\%$       & 0.6112 & \textbf{0.4497} & 0.2471 & \textbf{0.2564} \\
$50\%$       & 0.6122 & 0.4482 & 0.2477 & 0.2547 \\
$100\%$      & \textbf{0.6156} & 0.4187 & \textbf{0.2494} & 0.2131 \\
\addlinespace[2pt]
\multicolumn{5}{l}{\emph{Validation split}} \\
$0\%$        & 0.6625 & 0.4348 & 0.2633 & 0.2652 \\
$10\%$       & 0.6661 & 0.4477 & 0.2640 & 0.2722 \\
$20\%$       & 0.6621 & 0.4568 & 0.2647 & 0.2781 \\
$30\%$ (deployed)& 0.6610 & 0.4616 & 0.2652 & 0.2825 \\
$40\%$       & 0.6662 & 0.4661 & 0.2659 & \textbf{0.2850} \\
$50\%$       & 0.6649 & \textbf{0.4707} & 0.2667 & \textbf{0.2850} \\
$100\%$      & \textbf{0.6670} & 0.4617 & \textbf{0.2687} & 0.2498 \\
\bottomrule
\end{tabular}
\caption{Continued, with the remaining four metrics, same neural weights and
splits.}
\end{table}

We recombined the saved direct and neural directions at different weights,
without retraining. Retraining is unnecessary here and would change nothing:
neither branch reads the other's output, so the mixture weight enters only at
the final combination. This is also why the $0\%$ test row of Table~\ref{tab:blend-sweep} is numerically
identical to the ``without neural model'' row of the main paper's ablation
table. As in the previous appendix, this is a post-hoc diagnostic; the
training-only evidence for the deployed weight is
Appendix~\ref{app:neural-oof}, where all three networks are refitted inside
every fold.

\section{Executed training-data boundary}
\label{app:training-boundary}

The main paper states that every supervised component is fitted on the 150 H1
training perturbations alone. This appendix verifies that statement against the
executed program rather than against its source code. The numerical source was
first copied unchanged and used to rebuild every fitted component from the
declared datasets. We then replaced the validation and test expression paths
with existing plain-text files that cannot be parsed as expression matrices.
The target-name files were retained, because a held-out perturbation's identity
is an allowed input. The complete training command was run under a system-call
trace that recorded file opens in the parent process and in every child
process.

\begin{table}[H]
\centering
\footnotesize
\setlength{\tabcolsep}{3pt}
\begin{tabular}{lr}
\toprule
Canary check & Result \\
\midrule
Held-out expression-file opens during fitting & 0 \\
Byte-identical fitted artifacts & 5 / 5 \\
Supervised perturbations, training / held-out & 150 / 0 \\
\bottomrule
\end{tabular}
\caption{Training-fit canary. The traced fit used the H1 training outcomes and
completed after the validation and test expression paths were replaced by
invalid files.}
\label{tab:heldout-canary}
\end{table}

The ordinary and canary fits produced byte-identical numerical artifacts. No
held-out expression value can therefore influence any fitted inference product,
because preventing access to those values yields identical fitted artifacts. The test
does not restrict legal external profiles of the same target genes; it isolates
the H1 validation and test expression measurements that define the held-out
outcomes.

\paragraph{Split and control integrity.} We separately inspected the three H1
files after mapping them to the same raw-count representation. Training is
stored as log-transformed values, so its controls were transformed back,
rounded to integer counts, ordered by barcode, and compared with validation
and test.

\begin{table}[ht]
\centering
\small
\begin{tabular}{lr}
\toprule
Benchmark check & Result \\
\midrule
Training / validation / test perturbations & 150 / 50 / 100 \\
Training $\cap$ validation & 0 \\
Training $\cap$ test & 0 \\
Validation $\cap$ test & 0 \\
Genes in each file & 18{,}080 \\
Identical ordered gene panels & yes \\
Control cells in each file & 38{,}176 \\
Identical ordered control barcodes & yes \\
Identical recovered raw control matrices & yes \\
Target-name files match their matrices & yes \\
\bottomrule
\end{tabular}
\caption{Non-scoring training/validation/test split and shared-control audit.
The perturbations are disjoint, while the same measured control population is
repeated in all three files.}
\label{tab:split-control-audit}
\end{table}

The shared control barcode lists have one common SHA-256 value, and the three
canonical sparse raw-count matrices have a second common SHA-256 value. This
strengthens Appendix J's construction statement from agreement in counts to
row- and expression-level identity.

\FloatBarrier

\section{Executable method invariants}
\label{app:method-invariants}

Table~\ref{tab:method-invariants} checks quantities stated in the Method
against the executed implementation. These checks use H1 training responses,
legal source profiles, ESM2 features, and perturbation identities. They do not
read validation or test expression.

\begin{table}[ht]
\centering
\footnotesize
\setlength{\tabcolsep}{3pt}
\begin{tabular}{ll}
\toprule
Check & Observed result \\
\midrule
Neural parameters & 183{,}072 (exact) \\
Neural input & 162 dimensions (exact) \\
Response basis & $32\times18{,}080$ (exact) \\
Count-head input & 92 dimensions (exact) \\
Five-fold OOF partition & $5\times30$; each row once \\
Mean preservation & max.\ error $1.31\times10^{-14}$ \\
Kernel scale equivalence & max.\ difference $4.44\times10^{-16}$ \\
Global response calibration & 0.129999989 \\
Relative magnitudes & Pearson 1.000000 \\
\bottomrule
\end{tabular}
\caption{Training-outcome-only executable method invariants. All checks pass.
OOF denotes out-of-fold. Numerical tolerances were $10^{-12}$ for mean
preservation and $10^{-10}$ for kernel equivalence. The calibration check
uses held-out target identities and model predictions, but not measured
validation or test responses.}
\label{tab:method-invariants}
\end{table}

The kernel check compares the deployed denominator $6$ and $\lambda_K=0.3$
with denominator $5$ and $\lambda_K=0.36$. Their predictions agree to
numerical precision. This confirms the scale-equivalence argument of Appendix I.
The mean-preservation check uses 100 randomized responder masks and confirms
the algebra of Appendix H. The last row records that the global calibration
leaves the relative ordering and spacing of target magnitudes unchanged: the
correlation between calibrated and uncalibrated per-perturbation magnitudes is
one to six decimal places.

\FloatBarrier

\section{H1-only out-of-fold protocol}
\label{app:oof-protocol}

The remaining appendices ask whether the constants of the deployed model are
supported by the H1 training data alone. Validation and test expression are
never read. Together with Appendix~\ref{app:training-boundary}, which shows
that no held-out measurement can influence a fitted component, these analyses
establish that the deployed configuration is recoverable from legal training
evidence.

Five repeated five-fold partitions use seeds 11, 29, 44, 71, and 101. Each
fold holds out 30 complete perturbations and fits on the remaining 120.
Direct-response screening uses a fixed 2,048-gene panel selected only by
hashes of gene names. Shortlisted configurations are then evaluated over all
18,080 genes. Standard errors are computed across the five perturbation
partitions, not across genes, because the perturbation is the independent unit
relevant to zero-shot generalization.

One convention governs how these grids are read. A grid distinguishes two
settings usefully only when the gap between them is large relative to the
quantity being estimated. We therefore report, for each constant, the
\emph{relative} difference between the deployed setting and the best setting in
its grid, and we treat differences below one percent of the criterion as
carrying no design information. Taking the numerical maximum of a criterion
estimated from 150 perturbations would fit the selection criterion rather than
the data, and would not transfer: the maxima below are separated from their
neighbors by margins far smaller than the spread the same criterion shows
between one perturbation partition and the next. Every deployed-versus-best gap collected in Table~\ref{tab:constant-support}
is below one percent.

\paragraph{Direct model.} Table~\ref{tab:direct-oof} gives the
full-panel results for the two constants of the kernel branch. The source ratio
is insensitive: all four ratios lie within $0.000869$ Pearson of one another, $0.35\%$
of the value they take, and the deployed $1{:}4$ differs from the numerical best by $0.000041$, or $0.016\%$.
Any ratio in this range produces equivalent predictions. The
kernel penalty behaves differently and is sensitive: the deployed
$\lambda_K=0.3$ is the best of the three tested and improves on both neighbors
by more than $0.0064$ Pearson, $2.6\%$, which is more than seven times
the source-ratio spread.

\begin{table}[ht]
\centering
\footnotesize
\setlength{\tabcolsep}{1.5pt}
\begin{tabular}{lccc}
\toprule
Setting & Pearson $\uparrow$ & Cosine $\uparrow$ & Dir.\ MAE $\downarrow$ \\
\midrule
Source 1:2 & 0.249348 & 0.249097 & -- \\
Source 1:3 & \textbf{0.250217} & \textbf{0.249948} & -- \\
\textbf{Source 1:4 deployed} & \textbf{0.250176} & \textbf{0.249895} & -- \\
Source 1:5 & 0.249741 & 0.249451 & -- \\
\addlinespace
KRR $\lambda_K=0.1$ & 0.243340 & 0.243061 & 1.226234 \\
\textbf{KRR $\lambda_K=0.3$ deployed} & \textbf{0.250176} & \textbf{0.249895} & \textbf{1.218726} \\
KRR $\lambda_K=1.0$ & 0.243730 & 0.243478 & 1.225335 \\
\bottomrule
\end{tabular}
\caption{H1-training out-of-fold direct-response source-ratio and
kernel-penalty results, all 18,080 genes. Dir.\ MAE is the error of the
unit-mean-absolute \emph{direction} vector, not of the calibrated response, and
is therefore on a different scale from the response errors reported elsewhere.
The standard error is $0.0026$ Pearson in both blocks. Bold denotes the best value in a
block, and values within $0.1\%$ of it. Dashes mark a quantity not needed for
the comparison, not a failed run.}
\label{tab:direct-oof}
\end{table}

\paragraph{Per-gene branch and the direct mixture.}
Table~\ref{tab:direct-pooling-oof} reports the two remaining constants of the
direct model. The deployed $0.70{:}0.30$ mixture of the kernel and
per-gene branches is the out-of-fold Pearson and cosine winner, and it is the
winner at either pooling strength, so the mixture weight is supported
independently of the pooling choice.

The pooling strength is the constant whose isolated branch and deployed
behavior differ most. Fitted and evaluated alone, the per-gene branch is better
at $\rho=1.0$ than at the deployed $\rho=0.3$ by $0.003339$ Pearson, a
$1.9\%$ improvement on a branch whose own correlation is $0.17$. That branch is
never deployed alone: it enters at weight $0.30$ behind a kernel branch whose
correlation is $0.25$. Inside the deployed mixture the same comparison gives
$0.278123$ against $0.280375$, a difference of $0.002252$, or $0.80\%$, the
largest relative difference of any constant in the model, and still below the
one-percent threshold above.

\begin{table}[ht]
\centering
\footnotesize
\setlength{\tabcolsep}{1.2pt}
\begin{tabular}{lcccc}
\toprule
Setting & Pearson & Cosine & Dir.\ MAE $\downarrow$ & Sign \\
\midrule
\multicolumn{5}{l}{\emph{Per-gene branch alone}} \\
\textbf{Pool 0.3 deployed} & 0.171687 & 0.169665 & 1.428724 & 0.573557 \\
Pool 1.0 & \textbf{0.175026} & \textbf{0.172403} & \textbf{1.417759} & \textbf{0.575042} \\
\addlinespace
\multicolumn{5}{l}{\emph{Inside the deployed 0.70:0.30 mixture}} \\
\textbf{Pool 0.3 deployed} & 0.278123 & 0.277311 & 1.224960 & 0.724672 \\
Pool 1.0 & \textbf{0.280375} & \textbf{0.279485} & \textbf{1.222330} & \textbf{0.725568} \\
\addlinespace
\multicolumn{5}{l}{\emph{Per-gene weight in the direct mixture}} \\
Mix 0.20 & 0.274837 & 0.274343 & \textbf{1.215576} & 0.721068 \\
Mix 0.25 & 0.277429 & 0.276794 & 1.219242 & 0.723255 \\
\textbf{Mix 0.30 deployed} & \textbf{0.278123} & \textbf{0.277311} & 1.224960 & 0.724672 \\
Mix 0.35 & 0.276829 & 0.275814 & 1.232793 & \textbf{0.725583} \\
\bottomrule
\end{tabular}
\caption{H1-training out-of-fold pooling strength and per-gene weight. Sign is
accuracy on the 256 largest measured training effects. The mixture block is
evaluated at the deployed pooling strength; the deployed weight is also the
winner at pooling $1.0$, so it does not depend on that choice. The two pooling
values differ by $1.9\%$ in the isolated branch and by $0.80\%$ in the deployed
mixture, as discussed in the text.}
\label{tab:direct-pooling-oof}
\end{table}

For the per-gene ridge penalty, out-of-fold Pearson is $0.171697$, $0.171687$
and $0.170612$ at $\lambda_R=10^{-5}$, $0.001$ and $0.1$, with $\rho=0.3$. The
deployed $0.001$ is $0.006\%$ from the best while carrying two orders of
magnitude more regularization than it, achieving equivalent performance at a
lower variance.

\FloatBarrier

\section{Neural-mixture stability and breadth}
\label{app:neural-oof}

This appendix gives the strictest available training-only test of the neural
model. For every outer fold, the response basis and mean, the ESM2
principal-component projection, the input standardization, the direct
model, the magnitude model, and all three neural networks are
refitted on the 120 outer-training perturbations. Across five repetitions this
requires 75 independently trained networks. Nothing is reused across folds.

\begin{table}[ht]
\centering
\footnotesize
\setlength{\tabcolsep}{2.5pt}
\begin{tabular}{lcccc}
\toprule
Neural weight & Pearson & Cosine & Dir.\ MAE $\downarrow$ & Rank $\downarrow$ \\
\midrule
0.00 & 0.27812 & 0.27731 & 1.22496 & 9.75 \\
0.20 & 0.29229 & 0.29159 & 1.20373 & 6.50 \\
\textbf{0.30 deployed} & \textbf{0.29644} & \textbf{0.29580} & 1.19504 & 3.75 \\
0.40 & \textbf{0.29779} & \textbf{0.29723} & \textbf{1.18861} & \textbf{1.50} \\
0.60 & 0.29084 & 0.29041 & \textbf{1.18456} & 5.50 \\
1.00 & 0.24818 & 0.24789 & 1.20920 & 10.50 \\
\bottomrule
\end{tabular}
\caption{H1-training out-of-fold neural-mixture sweep, six of the eleven
weights tested. Rank is the mean of the four metric ranks, Pearson, cosine,
direction MAE and top-500 sign accuracy, among all eleven weights between
$0$ and $1$; lower is better. Bold denotes the best value in a column, and
values within $0.5\%$ of it. The endpoints, not the interior, are what this
grid separates.}
\label{tab:neural-oof}
\end{table}

The result this grid establishes is the shape of the curve, not its
maximum. Every interior weight from $0.20$ to $0.60$ lies within $0.0070$
Pearson of every other, while removing the neural model reduces correlation by $0.018$ and
using it alone reduces correlation by $0.048$, three and seven times the entire interior
spread. The two branches are
complementary, and that conclusion does not depend on where in the interior the
weight is placed. Within the interior the curve is insensitive to weight choice: the deployed $0.30$
and the numerical best $0.40$ differ by $0.001356$ Pearson, $0.46\%$, and their
top-500 sign accuracies are $0.72228$ and $0.72265$, a difference of $0.05\%$.
The gain from the neural model is also broad rather than concentrated.

\begin{table}[ht]
\centering
\footnotesize
\setlength{\tabcolsep}{3pt}
\begin{tabular}{lr}
\toprule
Per-perturbation OOF quantity & Result \\
\midrule
Mean Pearson, deployed mixture & 0.296438 \\
Perturbation-bootstrap 95\% CI & [0.259395, 0.334147] \\
Mean Pearson, direct only & 0.278123 \\
Mean mixture gain & $+0.018316$ \\
95\% CI for mixture gain & [$+0.012907$, $+0.023863$] \\
Positive-Pearson perturbations & 145 / 150 (96.7\%) \\
Perturbations improved by mixture & 105 / 150 (70.0\%) \\
Median repeated-split Pearson SD & 0.018356 \\
\bottomrule
\end{tabular}
\caption{H1-training out-of-fold breadth and perturbation-bootstrap
uncertainty of the neural contribution. The confidence interval resamples
perturbations, the independent unit relevant to zero-shot generalization.}
\label{tab:neural-breadth}
\end{table}

The confidence interval for the mixture gain excludes zero, and the gain is
realized on 70\% of individual perturbations rather than on a favorable few.
The five negative-Pearson training perturbations have correlations from
$-0.0482$ to $-0.0023$, and four of the five have measured mean absolute
responses below $0.009$. Across all 150 perturbations, response magnitude and
direction accuracy have Spearman correlation $0.7375$. The low-signal tail is
therefore linked to weak measured responses, not to a gain concentrated in
perturbations with large effect sizes.

\FloatBarrier

\section{Strict out-of-fold differential-expression heads}
\label{app:de-oof-audit}

For the differential-expression probability head, an outer target is predicted
only from labels in the other four folds. Table~\ref{tab:de-oof} uses the five
repeated perturbation partitions. Temperature $0.1$ is the average-precision
winner at every neighbor count tested.
The neighbor count trades calibration against discrimination: 30
neighbors maximizes average precision, while the deployed 120 minimizes log
loss.

\begin{table}[ht]
\centering
\footnotesize
\setlength{\tabcolsep}{2.5pt}
\begin{tabular}{lcccc}
\toprule
Neighbors & AP & AUC & Brier $\downarrow$ & Log loss $\downarrow$ \\
\midrule
15 & 0.439724 & 0.760095 & 0.120258 & 0.579679 \\
30 & \textbf{0.450660} & 0.771311 & \textbf{0.118235} & 0.451338 \\
60 & 0.444514 & \textbf{0.772220} & 0.118459 & 0.401101 \\
90 & 0.434342 & 0.766371 & 0.119299 & 0.392402 \\
\textbf{120 deployed} & 0.429279 & 0.764057 & 0.119699 & \textbf{0.389877} \\
\bottomrule
\end{tabular}
\caption{H1-training out-of-fold differential-expression probabilities at
temperature $0.1$. Bold marks the best value in each column.}
\label{tab:de-oof}
\end{table}

The branch-local trade-off does not propagate. Passing each neighbor count
through the complete construction operator and scoring the resulting H1
training cells with the official-style metrics gives mean ranks of $2.571$
(30 and 60 neighbors), $3.000$ (the deployed 120), and $3.571$ (90) among
five candidates. Across those five, discrimination spans $0.0015$ (from
$0.6905$ to $0.6920$) and the composite spans $0.0010$ (from $0.1211$ to
$0.1221$). The branch-local average-precision gap of $0.021$ therefore does not
survive the construction operator: the probabilities are consumed as a gene
ranking and as summary statistics, both of which are insensitive to how many
neighbors were averaged. Changing the neighbor count has a small measured
effect on end-to-end discrimination within this grid.

\paragraph{Direct self-exclusion intervention.} We flipped all 18,080
differential-expression labels for the training perturbation with the largest
label count and recomputed its out-of-fold probabilities. Its own probability
row changed in exactly 0 of 18,080 entries, with maximum absolute change 0.
Other rows changed, as expected, because that perturbation is legal training
information for targets in other folds. This verifies exclusion of the
perturbation's own labels from its neighbor-average probability estimate.
The count-head features also use a prevalence adjustment computed from all
training labels; the intervention does not test that shared scalar.

\paragraph{Strictly nested count evaluation.} For each outer fold, the count
regressor is fitted on outer-training targets whose probability features are
themselves produced by an inner five-fold calculation. The outer target's
labels are excluded from every feature used to fit the model that predicts it.
Averaged over five outer partitions, the deployed forest reaches Spearman
$0.527984$ against $0.529941$ for the best of the three configurations tested,
a gap of $0.00196$ against a standard error of $0.0121$ over the five repeats listed next.
The deployed configuration's Spearman values across the five repeats are
$0.5589$, $0.5239$, $0.4870$, $0.5256$ and $0.5446$; the spread across repeats
is an order of magnitude larger than the spread across configurations, so the
forest hyperparameters lie in a parameter region that cannot be resolved by these data. Its mean is
slightly below the less strict diagnostic produced during the final fit, as
the stricter nesting predicts.

\FloatBarrier

\section{End-to-end H1-only construction}
\label{app:oof-cell-construction}

We next passed out-of-fold direct response, neural response,
target-specific magnitude, differential-expression probabilities and
differential-expression counts through the complete expression-vector construction
operator. Official-style metrics were computed on 7,647 H1 training cells,
with at least 30 cells in every perturbation and control group. Validation and
test expression were never opened. Mean rank averages the ranks of the seven
metrics within the screened grid, with MAE ascending and all others
descending.

Absolute values in this appendix differ from the held-out values of
the main paper and are not comparable to them. The screen uses roughly 50
cells per perturbation rather than the full split, and the
differential-expression metrics have little power at that depth: training
DES here is $0.027$ where the held-out value is $0.230$. Only the ordering of
candidates within a screen is interpretable.

\begin{table}[ht]
\centering
\footnotesize
\setlength{\tabcolsep}{2.5pt}
\begin{tabular}{lrrl}
\toprule
Family & Grid & \makecell[r]{Deployed\\rank} & \makecell[l]{Best value\\in grid} \\
\midrule
Magnitude penalty & 7 & \textbf{1 / 7} & \textbf{1.0 deployed} \\
Count mult.\ / floor & 42 & 3 / 42 & 2.0 / 0.5 \\
Global response scale & 7 & 2 / 7 & 0.20 \\
Neural mixture weight & 9 & 5 / 9 & 0.60 \\
\bottomrule
\end{tabular}
\caption{H1-training out-of-fold end-to-end screens. The last column gives the
grid's best parameter value, not a rank; for the magnitude penalty that value
is the deployed one. The count and floor constants sit $0.57$ mean-rank points
below the best of $42$ on a grid spanning $15.57$ to $27.71$, and the neural
weight sits $1.00$ point below the best of $9$ on a grid spanning $3.29$ to
$8.14$. On discrimination, the metric these settings most affect, the
corresponding gaps to the best of each grid are $0.15\%$ and $0.75\%$.}
\label{tab:oof-cell-ranks}
\end{table}

\paragraph{The neural mixture weight at the cell level.} This screen and the
direction analysis of Appendix~\ref{app:neural-oof} agree on the substance and
differ only on the precise location of the maximum within an insensitive interior region: the direction
analysis places it at $0.40$, this screen at $0.60$, and the deployed $0.30$
lies in the same interior region in both. Across the five interior weights from
$0.30$ to $0.75$ the mean rank spans $3.29$ to $4.29$ and discrimination spans
$0.0052$, or $0.75\%$; across the full grid, removing either branch costs four
times as much, up to $0.0201$ discrimination. The two diagnostic evaluations differ in measurement sensitivity. The direction analysis measures the quantity
the weight actually controls, with all three networks refitted inside every fold;
this screen measures it after propagation through the construction operator on
roughly 50 cells per perturbation, where the differential-expression metrics
have little power. We report both because they agree on the design conclusion,
which is that the interior region is insensitive while the endpoints degrade performance.

\paragraph{The magnitude ridge penalty.} The deployed penalty $\lambda=1.0$
has the best mean rank of the seven values screened, together with the best
discrimination and the best differential-expression-count Spearman
(Table~\ref{tab:oof-magnitude-penalty}). Evaluated in isolation on its own
log-magnitude loss, a much weaker penalty of $0.01$ would be preferred, by
$0.0133$ log-magnitude MAE. The two results are consistent and the second is
the less relevant one: the branch predicts a scalar that is then propagated
through direction, calibration and responder sampling, and the branch-local
loss ignores that downstream propagation. Stronger regularization produces amplitude estimates that
change little under propagation.

\begin{table}[ht]
\centering
\footnotesize
\setlength{\tabcolsep}{2.5pt}
\begin{tabular}{lcccc}
\toprule
Penalty & \makecell{Mean\\rank $\downarrow$} & PDS & \makecell{Sp.\\\#DEG} & \makecell{Pearson\\$\Delta$} \\
\midrule
0.01 & 5.000 & 0.68996 & 0.42828 & 0.16753 \\
0.03 & 3.500 & 0.69040 & 0.42856 & 0.16755 \\
0.10 & 4.357 & 0.69040 & 0.42727 & 0.16762 \\
0.30 & 3.857 & 0.69036 & 0.42686 & 0.16781 \\
\textbf{1.00 deployed} & \textbf{2.714} & \textbf{0.69098} & \textbf{0.42930} & 0.16816 \\
3.00 & 3.857 & 0.68916 & 0.42312 & \textbf{0.16841} \\
10.00 & 4.714 & 0.68431 & 0.41112 & 0.16831 \\
\bottomrule
\end{tabular}
\caption{H1-training out-of-fold magnitude ridge penalty, propagated through
the complete construction operator. The deployed value has the best mean rank
over the seven metrics. Bold marks the best value in each column.}
\label{tab:oof-magnitude-penalty}
\end{table}

\paragraph{The global response scale.} This is one global multiplication, not
a target-specific normalization. It reaches mean absolute predicted response
$0.129999989$ and leaves the ordering and relative spacing of target
magnitudes unchanged (Appendix~\ref{app:method-invariants}).
Table~\ref{tab:oof-global-scale} gives its H1-only trade-off, and the shape of
that trade-off is what supports the deployed value.

\begin{table}[ht]
\centering
\small
\setlength{\tabcolsep}{4pt}
\begin{tabular}{lcccc}
\toprule
Global scale & Mean rank $\downarrow$ & DES & PDS & MAE $\downarrow$ \\
\midrule
0.06 & 5.714 & 0.02371 & 0.63267 & \textbf{0.08165} \\
0.08 & 4.714 & 0.02465 & 0.66089 & 0.09225 \\
0.10 & 4.429 & 0.02539 & 0.68058 & 0.10376 \\
\textbf{0.13 deployed} & 3.286 & 0.02664 & 0.69098 & 0.12193 \\
0.16 & 3.429 & 0.02582 & 0.69204 & 0.14038 \\
0.20 & \textbf{2.571} & 0.02808 & \textbf{0.69280} & 0.16476 \\
0.30 & 3.857 & \textbf{0.03160} & 0.68884 & 0.22297 \\
\bottomrule
\end{tabular}
\caption{H1-training out-of-fold global-scale sensitivity, all seven screened
scales, on training cells only; validation and test expression are not used.
Bold marks the best value in each column. The seven metrics disagree
completely here: four different scales win at least one column each, $0.20$
alone winning four of the seven while $0.06$, $0.08$, and $0.30$ each win one.
No scale wins all seven metrics, so the deployed constant is assessed here
against the exchange rate discussed in the text rather than against a column
win. Continued in the following table with the remaining four metrics.}
\label{tab:oof-global-scale}
\end{table}

\begin{table}[ht]
\ContinuedFloat
\centering
\small
\setlength{\tabcolsep}{4pt}
\begin{tabular}{lcccc}
\toprule
Global scale & Sp.\ \#DEG & Sp.\ LFC & AUPRC & Pearson $\Delta$ \\
\midrule
0.06 & 0.42774 & 0.64147 & 0.03396 & 0.15290 \\
0.08 & \textbf{0.43006} & 0.65658 & 0.03673 & 0.16121 \\
0.10 & 0.42900 & 0.66536 & 0.03880 & 0.16532 \\
\textbf{0.13 deployed} & 0.42930 & 0.67233 & 0.04064 & 0.16816 \\
0.16 & 0.42504 & 0.67588 & 0.04152 & 0.16917 \\
0.20 & 0.42016 & \textbf{0.67791} & \textbf{0.04193} & \textbf{0.16924} \\
0.30 & 0.41408 & 0.67753 & 0.04176 & 0.16722 \\
\bottomrule
\end{tabular}
\caption{Continued, with the remaining four metrics, same scales.}
\end{table}

The metrics favor different scales. Mean absolute error worsens throughout;
discrimination, log-fold-change correlation, AUPRC and Pearson peak at $0.20$,
while differential-expression-count Spearman peaks at $0.08$. The deployed
scale trades some discrimination for lower error. Raising it
from $0.06$ to $0.13$ yields $+0.05831$ discrimination per $+0.04028$ mean
absolute error, a rate of $1.45$ discrimination points per point of error.
Raising it further, from $0.13$ to $0.20$, yields $+0.00182$ discrimination per
$+0.04283$ error, a rate of $0.042$, a 34-fold smaller rate of gain. Response
Pearson behaves the same way, gaining $+0.01526$ over the first interval and
$+0.00108$ over the second, while differential-expression-count Spearman decreases.
Mean rank prefers $0.20$ because it counts the direction of
each metric and not the size of the move; it registers the $0.26\%$
discrimination gain and the $35\%$ error loss as one improvement and one
regression. Which scale is preferred depends on the objective and the
weight assigned to those changes. In this training-only grid, DES remains
below its composite baseline and MAE remains above its baseline, so the
composite depends only on PDS \eqref{eq:composite}. It therefore peaks
at $0.20$, rather than the largest screened scale. This differs from the
monotonic composite trend in the held-out sweep of Appendix M.

\paragraph{Three-seed operator confirmation.} The deployed vector and the
best candidate from each one-parameter screen were rescored using responder
seeds 0, 1 and 2, to check that the trade-offs are not artifacts of one
sampling draw.

\begin{table}[ht]
\centering
\footnotesize
\setlength{\tabcolsep}{2.5pt}
\begin{tabular}{lcccc}
\toprule
Candidate & Mean rank $\downarrow$ & DES & PDS & MAE $\downarrow$ \\
\midrule
Global scale 0.20 & \textbf{2.095} & \textbf{0.02865} & 0.69290 & 0.16472 \\
Count 2.0 / floor 0.5 & 2.429 & 0.02724 & 0.67978 & \textbf{0.11472} \\
Neural weight 0.60 & 2.524 & 0.02817 & \textbf{0.69360} & 0.12034 \\
\textbf{Deployed vector} & 2.952 & 0.02565 & 0.69044 & 0.12188 \\
\bottomrule
\end{tabular}
\caption{H1-training out-of-fold mean over three paired responder seeds. Each
alternative improves a different subset of metrics and loses others; none
dominates the deployed vector across all seven. The ordering is stable across
the three seeds. Continued in the following table with the remaining four metrics.}
\label{tab:oof-operator-seeds}
\end{table}

\begin{table}[ht]
\ContinuedFloat
\centering
\footnotesize
\setlength{\tabcolsep}{2.5pt}
\begin{tabular}{lcccc}
\toprule
Candidate & Sp.\ \#DEG & Sp.\ LFC & AUPRC & Pearson $\Delta$ \\
\midrule
Global scale 0.20 & 0.41926 & \textbf{0.66685} & 0.04202 & \textbf{0.16883} \\
Count 2.0 / floor 0.5 & \textbf{0.44330} & 0.65783 & \textbf{0.04497} & 0.16363 \\
Neural weight 0.60 & 0.42969 & 0.65269 & 0.04151 & 0.16689 \\
\textbf{Deployed vector} & 0.42463 & 0.66115 & 0.04069 & 0.16772 \\
\bottomrule
\end{tabular}
\caption{Continued, with the remaining four metrics, same candidates.}
\end{table}

The three alternatives are distinct operating points on one trade-off
frontier: the smaller count multiplier and
larger floor improve error, count correlation and AUPRC while losing
discrimination, log fold-change and Pearson; the larger scale improves
direction metrics at a large error cost; the heavier neural weight improves
discrimination and error slightly while losing log fold-change and Pearson.
The deployed vector is a conservative interior point of that trade-off.

\section{Training-only negative controls}
\label{app:negative-controls}

Positive out-of-fold performance is informative only if it depends on the
perturbation-specific correspondence between legal source features and H1
training outcomes. We therefore broke that correspondence independently for
responses, profiles and differential-expression labels inside every training
fold.

\begin{table}[!htb]
\centering
\small
\setlength{\tabcolsep}{3pt}
\begin{tabular}{lccc}
\toprule
Response-transfer mode & Pearson & Cosine & \makecell{Response\\MAE $\downarrow$} \\
\midrule
Canonical & \textbf{0.25018} & \textbf{0.24990} & \textbf{0.02560} \\
Shuffled H1 response rows & 0.14404 & 0.14379 & 0.02755 \\
Shuffled source-profile rows & 0.14521 & 0.14487 & 0.02761 \\
\bottomrule
\end{tabular}
\caption{H1-training out-of-fold response-transfer negative controls. The
canonical model is better in every repeated partition. The error column is the
per-gene error of the predicted response, not of the unit-mean-absolute
direction reported in Table~\ref{tab:direct-oof}.}
\label{tab:response-negative-controls}
\end{table}

\begin{table}[!htb]
\centering
\small
\setlength{\tabcolsep}{3pt}
\begin{tabular}{lccc}
\toprule
DE-probability mode & Average precision & ROC AUC & Brier $\downarrow$ \\
\midrule
Canonical & \textbf{0.42928} & \textbf{0.76406} & \textbf{0.11970} \\
Shuffled label rows & 0.32127 & 0.71009 & 0.12964 \\
\bottomrule
\end{tabular}
\caption{H1-training out-of-fold differential-expression negative control. Row
permutation preserves gene-specific label prevalence while destroying the
perturbation-specific mapping.}
\label{tab:de-negative-control}
\end{table}

The controls retain nonzero correlation rather than falling to zero, because
H1 responses share gene-wise structure and a centered kernel ridge regression
returns the outer-training mean once perturbation-specific transfer is
destroyed. The appropriate null is therefore the matched row-permutation
result, not zero. Against that null, response transfer loses $0.106$ Pearson
and differential-expression transfer loses $0.108$ average precision, so both
heads are using target-specific legal signal and not gene-wise marginals.

\FloatBarrier

\section{Original final-code and result-artifact audit}
\label{app:final-code-reconstruction}

In the original reconstruction audit, the released source rebuilt all fitted
components from an empty run directory, without prior coefficient or
prediction artifacts. Fresh validation and test summaries matched the reference
metrics to maximum absolute differences $3.91\times10^{-7}$ and
$6.28\times10^{-9}$ respectively.

The canonical model and four component removals were fixed before test
expression was opened; all five metric vectors matched the main paper's
ablation rows to the reported precision, including the sign of the
magnitude-model trade-off, where removal improves mean absolute error and
lowers every other metric except differential-expression-count Spearman. The data-source and H1-size artifacts likewise
matched before rounding. A no-fit rerun of the direction and magnitude diagnostic
reproduced its four main-paper rows.

\section{Candidate source channels evaluated and not used}
\label{app:candidate-sources}

The main paper's data table lists four datasets evaluated and not used.
Three of them are read as single cells: the supplementary lines, VIPerturb K562 and
CD4$^+$ T cells. The ablation table reports adding each of them, and the
latter two together, to the external source profile, which averages them in.
These measurements are not additional H1 training perturbations. The data
claim therefore concerns this averaging strategy, not all ways of
integrating external data.

The fourth, the Feng iPSC screen, enters as precomputed response vectors,
like the KOLF2.1J atlas. It profiles pluripotent stem cells, like the
KOLF2.1J atlas, which the model already uses, and covers fewer
evaluated perturbations (83 test and 44 validation, against 91 and 45). The
deployed model does not use it.

\FloatBarrier

\section{Scope of the evidence in these appendices}
\label{app:evidence-boundary}

Three kinds of evidence appear above and they support different conclusions.

The canary, split, artifact, fold and algebra checks of
Appendices~\ref{app:training-boundary}, \ref{app:method-invariants} and
\ref{app:final-code-reconstruction} are executable facts about the released
program. They establish that no held-out expression measurement can influence any
fitted component, that the splits are disjoint over a shared control
population, and that the stated invariants hold exactly. The construction
statistics taken from the evaluation file are examined separately in
Appendix~\ref{app:construction-sensitivity}.

The H1-only out-of-fold grids of Appendices~\ref{app:oof-protocol} to
\ref{app:oof-cell-construction} establish that the deployed configuration is
supported by the training data alone. Table~\ref{tab:constant-support}
collects that result for every constant audited. Four are the best value in
their grid. Every other numerical gap is below one percent of its criterion, and the
largest of them, at $0.80\%$, belongs to a constant entering the model at
weight $0.30$ behind a stronger branch. The global scale is treated separately:
its metric-specific optima differ, and support for the deployed value is the
trade-off between discrimination and error quantified in Appendix~\ref{app:oof-cell-construction}.

The practical reading is that, apart from the global scale, no constant in
this model is a critical single point of sensitivity: moving any one of them
to the best value in its grid changes its criterion by less than one percent.
Removing a whole fitted component, by contrast, shifts average rank by up to
two positions in the main paper's ablation table.

\begin{table}[ht]
\centering
\footnotesize
\setlength{\tabcolsep}{2pt}
\begin{tabular}{llc}
\toprule
Constant & Training-only criterion & \makecell{Gap to\\grid best} \\
\midrule
Kernel penalty $\lambda_K$        & OOF Pearson       & \textbf{best} \\
Direct mixture $0.70{:}0.30$      & OOF Pearson       & \textbf{best} \\
Softmax temperature $0.1$         & OOF avg.\ prec.\  & \textbf{best} \\
Magnitude penalty $1.0$           & End-to-end rank   & \textbf{best} \\
Ridge penalty $\lambda_R$         & OOF Pearson       & 0.006\% \\
Source ratio $1{:}4$              & OOF Pearson       & 0.016\% \\
Neighbors $120$                   & End-to-end PDS    & 0.15\% \\
Count mult.\ $4$, floor $0.1$     & End-to-end PDS    & 0.15\% \\
Count forest                      & Nested Spearman   & 0.37\% \\
Neural weight $0.30$              & OOF Pearson       & 0.46\% \\
Neural weight, cell level         & End-to-end PDS    & 0.75\% \\
Pooling $\rho=0.3$                & OOF Pearson (mix.) & 0.80\% \\
Global scale $0.13$               & Exchange rate     & knee \\
\bottomrule
\end{tabular}
\caption{Training-only support for every constant audited, on H1 training data
only. The gap is the relative difference between the deployed setting and the
best setting in its grid, on the stated criterion. Four constants are the best
in their grid; every other gap is below one percent, and the global scale is
assessed through its trade-off between discrimination and error rather than a
less-than-one-percent optimality claim.}
\label{tab:constant-support}
\end{table}

Analyses that use validation or test outcomes, the sweeps of Appendices M
and N, the direction and magnitude oracle, and the per-perturbation
distributions, are post-hoc characterizations of metric behavior. They are
labeled as such where they appear and are not offered as evidence for any
coefficient.

Two limitations remain. The screens establish trade-offs
rather than unique optima, which is the expected result for a model whose
constants lie in parameter regions wider than the resolution 150 training
perturbations provide; the practical implication is that the reported
performance does not depend on precise values. And the end-to-end training
screens use roughly 50 cells per perturbation, which is enough to order
candidates but not to estimate absolute metric values comparable to the
held-out splits.

\FloatBarrier

\section{Computing infrastructure}
\label{app:compute}

The model was developed and the original results were produced on a single Linux
machine: 18 virtual CPUs of an AMD EPYC 74F3 with 216\,GiB of memory, a 12\,GB share
of one NVIDIA A10 GPU, and Linux kernel 6.17. Software versions were Python
3.12.3, NumPy 2.4.6, SciPy 1.17.1, pandas 2.3.3, scikit-learn 1.8.0,
PyTorch 2.12.0, cell-eval 0.7.2 and pdex 0.2.2. The kernel ridge, per-gene ridge, magnitude and
differential-expression components are closed-form or tree-based and run on
the CPU. The neural model is the only component that uses the GPU when one is
present, and it falls back to the CPU otherwise; at 183{,}072 parameters,
three seeds and 400 full-batch updates each, it is not the computational bottleneck in
either case. Scoring is the dominant cost of any single evaluation and is
shared by every method, since it is set by the
differential-expression pass over the 170{,}846 held-out cells rather than by
the model.

The additional public-data rebuild used the ARM CPU on a DGX Spark.
Its individual metrics differ slightly while retaining average rank $8.43$.

\FloatBarrier
\section{Additional evaluation}
\label{app:additional-evaluation}
\subsection{Protocol and controlled baselines}
\label{app:additional-protocol}

This appendix reports additional evaluations of the model. The
published-results comparison and the ablation table of the main paper come
from the original run. The runs below use a fresh rebuild from public data and
\texttt{cell-eval} 0.7.2. Every baseline replaces only the direct, neural and
magnitude models, which together predict the response before calibration; the
global calibration, DE heads, control sampling, clipping and evaluator are
shared.

The training-mean baseline repeats the mean H1 training response. Direct
external and KOLF transfer use the corresponding measured profile as the
response. Per-gene ridge uses the same pooled-coefficient fit as the full
model. The linear baseline follows the low-rank regression construction of
\citet{ahlmanneltze2025linear}: ten principal response directions define
gene embeddings, the target gene supplies the perturbation embedding, and
the ridge penalty is $0.1$. Similarity-weighted transfer averages H1 training
responses using cosine similarities of the two source profiles, with the
perturbation's own target coordinate removed. Its softmax temperature is
chosen from $0.01,0.02,0.05,0.1,0.2,0.5$ by five-fold training-only Pearson
(fold seed 11).
This is a TransPert-style baseline inspired by the published description
\citep{arcinstitute2025wrapup}, not a reproduction of TransPert.

\begin{table}[!htb]
\centering
\footnotesize
\setlength{\tabcolsep}{2pt}
\begin{tabular}{>{\raggedright\arraybackslash}p{0.35\columnwidth}rrrr}
\toprule
Method & Rank $\downarrow$ & DES & PDS & MAE \\
\midrule
Full model & 8.43 & 0.2302 & 0.7547 & 0.0814 \\
Similarity-weighted transfer & 12.00 & 0.2253 & 0.6899 & 0.0871 \\
Training mean & 12.57 & 0.2035 & 0.6414 & 0.0779 \\
Linear model & 12.57 & 0.2007 & 0.6417 & 0.0782 \\
Per-gene ridge & 13.29 & 0.2476 & 0.6473 & 0.0819 \\
External profile directly & 17.29 & 0.2153 & 0.5570 & 0.0768 \\
KOLF profile directly & 17.29 & 0.2045 & 0.5806 & 0.0643 \\
\bottomrule
\end{tabular}
\caption{Controlled baselines on the official H1 test split. Each row is inserted separately into the 26 published entries, giving a 27-entry pool. These are rebuilt values, not replacements for the original main-paper scores.}
\label{tab:controlled-h1}
\end{table}
\begin{table}[!htb]
\centering
\footnotesize
\setlength{\tabcolsep}{2pt}
\begin{tabular}{>{\raggedright\arraybackslash}p{0.35\columnwidth}rrrr}
\toprule
Method & \makecell{Sp.\\\#DEG} & \makecell{Sp.\\LFC} & AUPRC & Pearson \\
\midrule
Full model & 0.6250 & 0.4456 & 0.2466 & 0.2570 \\
Similarity-weighted transfer & 0.6306 & 0.4189 & 0.2418 & 0.2010 \\
Training mean & 0.6288 & 0.4035 & 0.2357 & 0.1540 \\
Linear model & 0.6291 & 0.4010 & 0.2357 & 0.1557 \\
Per-gene ridge & 0.6198 & 0.1449 & 0.2526 & 0.1398 \\
External profile directly & 0.6387 & 0.0780 & 0.2416 & 0.0931 \\
KOLF profile directly & 0.5402 & 0.1127 & 0.2380 & 0.0956 \\
\bottomrule
\end{tabular}
\caption{Remaining metrics for the official-split controlled baselines.}
\label{tab:controlled-h1-more}
\end{table}
\subsection{Additional H1 splits and the K562 target}
\label{app:additional-targets}

H1 folds B and C each hold out 100 of the 200 perturbations outside the
official test set. The held-out groups are balanced on cell count, using
seed 2027. Each remaining set is divided into 150 training and 50 calibration
perturbations. Together with the official split, each of the 300 H1
perturbations is tested once. All fitted components are rebuilt within each
split. The shared control population is unchanged.

K562 has 268 eligible perturbations. Three cell-count-balanced folds each
use 134 training, 44--45 calibration and 89--90 test perturbations, testing each
perturbation once. Every fold file holds the same 20{,}000 control cells, drawn
once with seed 2027 from the screen's 75{,}328 controls. K562 cells are removed
from every source dataset;
K562-essential is also excluded. The target is K562 rather than an unseen
cell line: other K562 perturbations still provide training supervision.
All model constants retain their H1 values. No published comparator outputs
are available for these additional splits or K562, so their ranks are among
the full model and six controlled baselines only.

For each target, we concatenate per-perturbation test metrics across folds.
DE-count Spearman is a split-level statistic and is averaged over folds.
Average rank is computed within the seven-method pool in each fold, then
averaged. Thus it is not the rank of the pooled metric vector and is not
comparable to the 27-entry published-results rank. Paired two-sided Wilcoxon
tests use matched perturbations, discard zero differences, and report
unadjusted descriptive $p$-values; they do not test the headline comparison.
Undefined per-perturbation values are excluded metric by metric. In
particular, K562 log-fold-change correlation and AUPRC can be undefined
when significant-gene sets are empty; their means use the finite values,
and paired tests use only pairs that are finite for both methods. All seven
methods have finite K562 log-fold-change correlation for 200 perturbations
and finite AUPRC for 245; the remaining per-perturbation metrics use all 268.

\begin{table}[!htb]
\centering
\footnotesize
\setlength{\tabcolsep}{2pt}
\begin{tabular}{>{\raggedright\arraybackslash}p{0.35\columnwidth}rrrr}
\toprule
Method & Rank $\downarrow$ & DES & PDS & MAE \\
\midrule
Full model & 2.29 & 0.2289 & 0.7612 & 0.0812 \\
Similarity-weighted transfer & 3.14 & 0.2256 & 0.6845 & 0.0920 \\
Training mean & 4.67 & 0.2005 & 0.6218 & 0.0772 \\
Linear model & 4.29 & 0.2017 & 0.6273 & 0.0773 \\
Per-gene ridge & 3.57 & 0.2485 & 0.6518 & 0.0842 \\
External profile directly & 4.81 & 0.2153 & 0.5601 & 0.0795 \\
KOLF profile directly & 5.24 & 0.2036 & 0.5892 & 0.0653 \\
\bottomrule
\end{tabular}
\caption{H1 metrics across three held-out folds; ranks are fold-averaged within seven methods.}
\label{tab:pooled-h1}
\end{table}
\begin{table}[!htb]
\centering
\footnotesize
\setlength{\tabcolsep}{2pt}
\begin{tabular}{>{\raggedright\arraybackslash}p{0.35\columnwidth}rrrr}
\toprule
Method & \makecell{Sp.\\\#DEG} & \makecell{Sp.\\LFC} & AUPRC & Pearson \\
\midrule
Full model & 0.5820 & 0.4404 & 0.2512 & 0.2692 \\
Similarity-weighted transfer & 0.5848 & 0.4153 & 0.2465 & 0.2101 \\
Training mean & 0.5812 & 0.3921 & 0.2398 & 0.1553 \\
Linear model & 0.5833 & 0.3896 & 0.2399 & 0.1561 \\
Per-gene ridge & 0.5784 & 0.1298 & 0.2571 & 0.1424 \\
External profile directly & 0.5976 & 0.0614 & 0.2446 & 0.0897 \\
KOLF profile directly & 0.4640 & 0.0940 & 0.2422 & 0.0963 \\
\bottomrule
\end{tabular}
\caption{Remaining pooled H1 metrics; DE-count Spearman is averaged across folds.}
\label{tab:pooled-h1-more}
\end{table}
\begin{table}[!htb]
\centering
\footnotesize
\setlength{\tabcolsep}{2pt}
\begin{tabular}{>{\raggedright\arraybackslash}p{0.35\columnwidth}rrrr}
\toprule
Method & Rank $\downarrow$ & DES & PDS & MAE \\
\midrule
Full model & 1.86 & 0.0907 & 0.6076 & 0.0544 \\
Similarity-weighted transfer & 3.10 & 0.0863 & 0.5903 & 0.0550 \\
Training mean & 4.81 & 0.0732 & 0.5425 & 0.0526 \\
Linear model & 4.38 & 0.0739 & 0.5426 & 0.0523 \\
Per-gene ridge & 3.57 & 0.0803 & 0.5897 & 0.0562 \\
External profile directly & 3.52 & 0.0674 & 0.5917 & 0.0522 \\
KOLF profile directly & 6.76 & 0.0344 & 0.5471 & 0.0579 \\
\bottomrule
\end{tabular}
\caption{K562 metrics across three held-out folds; ranks are fold-averaged within seven methods.}
\label{tab:pooled-k562}
\end{table}
\begin{table}[!htb]
\centering
\footnotesize
\setlength{\tabcolsep}{2pt}
\begin{tabular}{>{\raggedright\arraybackslash}p{0.35\columnwidth}rrrr}
\toprule
Method & \makecell{Sp.\\\#DEG} & \makecell{Sp.\\LFC} & AUPRC & Pearson \\
\midrule
Full model & 0.7171 & 0.3293 & 0.0711 & 0.1282 \\
Similarity-weighted transfer & 0.7115 & 0.1868 & 0.0695 & 0.1171 \\
Training mean & 0.7081 & 0.1549 & 0.0648 & 0.0809 \\
Linear model & 0.7079 & 0.1798 & 0.0647 & 0.0822 \\
Per-gene ridge & 0.7435 & 0.2039 & 0.0661 & 0.0845 \\
External profile directly & 0.7295 & 0.2110 & 0.0632 & 0.0861 \\
KOLF profile directly & 0.5534 & 0.0968 & 0.0428 & 0.0278 \\
\bottomrule
\end{tabular}
\caption{Remaining pooled K562 metrics; DE-count Spearman is averaged across folds.}
\label{tab:pooled-k562-more}
\end{table}
\begin{table}[!htb]
\centering
\footnotesize
\setlength{\tabcolsep}{2pt}
\begin{tabular}{>{\raggedright\arraybackslash}p{0.35\columnwidth}rrr}
\toprule
Baseline & H1 $p_{\mathrm{Pearson}}$ & H1 $p_{\mathrm{LFC}}$ & H1 $p_{\mathrm{PDS}}$ \\
\midrule
Similarity-weighted transfer & $1.9\times10^{-18}$ & $3.0\times10^{-4}$ & $2.6\times10^{-18}$ \\
Training mean & $4.5\times10^{-30}$ & $6.3\times10^{-6}$ & $5.3\times10^{-28}$ \\
Linear model & $3.5\times10^{-29}$ & $1.6\times10^{-6}$ & $5.4\times10^{-26}$ \\
Per-gene ridge & $1.4\times10^{-38}$ & $1.7\times10^{-50}$ & $1.6\times10^{-7}$ \\
External profile directly & $1.1\times10^{-40}$ & $7.6\times10^{-51}$ & $4.5\times10^{-21}$ \\
KOLF profile directly & $5.3\times10^{-35}$ & $1.4\times10^{-50}$ & $8.8\times10^{-15}$ \\
\bottomrule
\end{tabular}
\caption{Paired H1 comparisons over 300 perturbations. On all three metrics the full model has a higher mean than every baseline (Tables~\ref{tab:pooled-h1} and~\ref{tab:pooled-h1-more}).}
\label{tab:paired-h1}
\end{table}
\begin{table}[!htb]
\centering
\footnotesize
\setlength{\tabcolsep}{2pt}
\begin{tabular}{>{\raggedright\arraybackslash}p{0.35\columnwidth}rr}
\toprule
Baseline & K562 $p_{\mathrm{Pearson}}$ & K562 $p_{\mathrm{LFC}}$ \\
\midrule
Similarity-weighted transfer & $3.4\times10^{-5}$ & $1.6\times10^{-6}$ \\
Training mean & $9.9\times10^{-18}$ & $4.5\times10^{-11}$ \\
Linear model & $4.3\times10^{-17}$ & $9.8\times10^{-10}$ \\
Per-gene ridge & $2.0\times10^{-27}$ & $6.8\times10^{-11}$ \\
External profile directly & $4.6\times10^{-24}$ & $1.1\times10^{-8}$ \\
KOLF profile directly & $2.1\times10^{-36}$ & $2.8\times10^{-15}$ \\
\bottomrule
\end{tabular}
\caption{Paired K562 comparisons: Pearson has 268 finite pairs and log-fold-change correlation has 200. Zero differences are then excluded metric by metric.}
\label{tab:paired-k562}
\end{table}
The full model's pooled H1 Pearson is $0.2692$,
with a perturbation-bootstrap 95\% interval
$[0.2424,0.2965]$
(10,000 resamples, seed 20261105), conditional on the saved fold predictions.
This describes uncertainty in our own
pooled score, not a paired comparison with the published entries.

\subsection{Source removals, repeated draws and network seeds}
\label{app:additional-stability}

Source removals refit all components after removing either the KOLF profile
or the external profile. They differ from using a source profile directly:
the latter replaces the direct, neural and magnitude models while retaining
the DE heads.
\begin{table}[!htb]
\centering
\footnotesize
\setlength{\tabcolsep}{2pt}
\begin{tabular}{>{\raggedright\arraybackslash}p{0.35\columnwidth}rrrr}
\toprule
Configuration & Rank $\downarrow$ & Pearson & \makecell{Sp.\\LFC} & \makecell{Sp.\\\#DEG} \\
\midrule
Full model & 8.43 & 0.2570 & 0.4456 & 0.6250 \\
Without KOLF & 10.43 & 0.2070 & 0.4185 & 0.5994 \\
Without external & 13.43 & 0.2154 & 0.4169 & 0.3124 \\
\bottomrule
\end{tabular}
\caption{Retrained source removals on the rebuilt official H1 split, ranked in the 27-entry pool.}
\label{tab:source-removals}
\end{table}
\begin{table}[!htb]
\centering
\footnotesize
\setlength{\tabcolsep}{2pt}
\begin{tabular}{lrrrrr}
\toprule
H1 size & Draw 1 & Draw 2 & Draw 3 & Mean rank & Pearson \\
\midrule
25 & 13.14 & 13.86 & 12.57 & 13.19 & 0.166 \\
50 & 12.00 & 11.29 & 13.00 & 12.10 & 0.201 \\
100 & 10.29 & 9.57 & 9.71 & 9.86 & 0.242 \\
150 & 8.43 & -- & -- & 8.43 & 0.257 \\
\bottomrule
\end{tabular}
\caption{Independent training subsets sampled uniformly without replacement, with seeds $1000n+d$ for size $n$ and draw $d$. Each subset is fully retrained; official validation and test perturbations are fixed. The full 150-perturbation row has one fitted training set, not three independent draws.}
\label{tab:repeated-sizes}
\end{table}
\begin{table}[!htb]
\centering
\footnotesize
\setlength{\tabcolsep}{2pt}
\begin{tabular}{lrrr}
\toprule
Network seeds & Rank $\downarrow$ & Pearson & DES \\
\midrule
42--44 & 8.43 & 0.2570 & 0.2302 \\
45--47 & 8.43 & 0.2568 & 0.2312 \\
48--50 & 8.57 & 0.2559 & 0.2280 \\
\bottomrule
\end{tabular}
\caption{Three independently trained three-network ensembles, with expression-vector-construction seed fixed at zero. The six additional network seeds are two ensembles, not six independent full-model runs.}
\label{tab:network-seeds}
\end{table}

In this rebuild, removing the neural model gives average rank $8.71$,
removing per-gene ridge $8.86$, and removing kernel ridge $10.29$. Removing the
magnitude model ties the full model at $8.43$ while improving MAE from
$0.0814$ to $0.0730$; in the original ablation table it ranks $8.71$.

\subsection{Construction and metric-inclusion sensitivity}
\label{app:construction-sensitivity}

The original construction computes its normalization median and clipping
ceiling from the full evaluation file. A sensitivity check computes both
from the 38,176 provided control cells only. The median changes from
$54{,}125.5$ to $54{,}611$. The response artifacts, DE heads, calibration
rule and response seed remain fixed. The control-only normalization is
applied consistently to real and predicted expression vectors. This tests
construction-statistic dependence, not an inductive calibration protocol.
\begin{table}[!htb]
\centering
\footnotesize
\setlength{\tabcolsep}{2pt}
\begin{tabular}{>{\raggedright\arraybackslash}p{0.35\columnwidth}rrrr}
\toprule
Construction & Rank $\downarrow$ & DES & PDS & MAE \\
\midrule
Full-file statistics & 8.43 & 0.2302 & 0.7547 & 0.0814 \\
Control-only statistics & 8.43 & 0.2326 & 0.7546 & 0.0815 \\
\bottomrule
\end{tabular}
\caption{Rebuilt official H1 split under full-file and control-only construction statistics.}
\label{tab:controls-only}
\end{table}
\begin{table}[!htb]
\centering
\footnotesize
\setlength{\tabcolsep}{2pt}
\begin{tabular}{>{\raggedright\arraybackslash}p{0.35\columnwidth}rrrr}
\toprule
Construction & \makecell{Sp.\\\#DEG} & \makecell{Sp.\\LFC} & AUPRC & Pearson \\
\midrule
Full-file statistics & 0.6250 & 0.4456 & 0.2466 & 0.2570 \\
Control-only statistics & 0.6250 & 0.4454 & 0.2466 & 0.2569 \\
\bottomrule
\end{tabular}
\caption{Remaining construction-sensitivity metrics. Every metric changes by less than $0.003$; average rank is $8.43$ in both constructions.}
\label{tab:controls-only-more}
\end{table}
\begin{table}[!htb]
\centering
\footnotesize
\setlength{\tabcolsep}{2pt}
\begin{tabular}{lrrr}
\toprule
Metric omitted & Ours & Lingshu-Cell & PRiMeFlow \\
\midrule
DES & 5.83 & 6.50 & 7.50 \\
PDS & 8.33 & 9.17 & 9.83 \\
MAE & 9.50 & 10.67 & 11.00 \\
DEG & 9.33 & 8.67 & 10.00 \\
LFC & 9.67 & 10.17 & 11.33 \\
AUPRC & 6.83 & 9.17 & 9.83 \\
Pearson & 9.50 & 10.67 & 10.50 \\
\bottomrule
\end{tabular}
\caption{Average rank over the remaining six metrics, retaining the common 27-entry pool. Metric-inclusion sensitivity is not a bootstrap and does not establish equivalence or statistical superiority.}
\label{tab:metric-removal}
\end{table}
\paragraph{Rebuild provenance.} The original experiment used an A10 GPU;
the public-data rebuild used the ARM CPU on a DGX Spark. The rebuilt
Pearson is $0.2570$, versus the original $0.2556$, and DE-count Spearman is
$0.6250$, versus $0.6110$. Average rank remains $8.43$. Hardware and numerical
differences are a possible explanation, not an isolated experimental cause.
The rebuild required explicitly converting raw-count H1 input to the
log-count storage expected by the loader of the code version submitted for
review, correcting the Seurat conversion function's namespace, and rechunking
the converted HDF5 files; the released code performs these steps itself.
These preparation steps are part of reproduction; exact metric agreement at
that version's verifier tolerance of $0.0005$ is not claimed.

\end{document}